\pdfoutput=1
\documentclass{article}

\usepackage[preprint]{neurips_2025}
\usepackage{caption}
\usepackage{subcaption}
\usepackage{amsmath,amssymb}
\allowdisplaybreaks
\usepackage{graphicx}
\usepackage{booktabs}
\usepackage{url}
\providecommand{\multirow}[3]{\smash{\raisebox{-1.1\normalbaselineskip}[0pt][0pt]{#3}}}
\usepackage{xspace}
\usepackage[dvipsnames]{xcolor}
\usepackage{colortbl}
\providecommand{\FloatBarrier}{}

\makeatletter
\DeclareRobustCommand\onedot{\futurelet\@let@token\@onedot}
\def\@onedot{\ifx\@let@token.\else.\null\fi\xspace}
\def\eg{\emph{e.g}\onedot} 
\def\ie{\emph{i.e}\onedot}

\def\etal{\emph{et al}\onedot}
\makeatother

\makeatletter
\AtBeginDocument{%
  \setlength{\leftmargini}{1.5em}%
  \def\@listi{\leftmargin\leftmargini
              \topsep 1pt
              \parsep 0pt
              \partopsep 0pt
              \itemsep 2pt}%
  \let\@listI\@listi
}
\makeatother

\makeatletter
\DeclareCaptionType{algorithm}[Algorithm][List of Algorithms]
\let\orig@algorithm\algorithm
\let\endorig@algorithm\endalgorithm
\renewenvironment{algorithm}[1][tbp]{%
  \orig@algorithm[#1]%
  \hrule height 0.8pt \kern 3pt%
  \captionsetup{labelfont=bf,labelsep=space,skip=3pt,font=small}%
}{%
  \kern 3pt \hrule height 0.8pt%
  \endorig@algorithm%
}
\newcounter{ALG@line}
\newdimen\ALG@indent
\newcommand{\Require}{\par\noindent\textbf{Require:}\space\ignorespaces}
\newcommand{\State}{\par\noindent\refstepcounter{ALG@line}{\footnotesize\theALG@line:}\hspace{0.6em}\hspace{\ALG@indent}\ignorespaces}
\newcommand{\For}[1]{\State \textbf{for}\ #1\ \textbf{do}\addtolength{\ALG@indent}{1.2em}\ignorespaces}
\newcommand{\EndFor}{\addtolength{\ALG@indent}{-1.2em}\ignorespaces}
\newcommand{\Return}{\textbf{return}\space}
\newcommand{\Comment}[1]{\hfill$\triangleright$\ #1}
\newenvironment{algorithmic}[1][1]{%
  \setcounter{ALG@line}{0}%
  \setlength{\ALG@indent}{0em}%
  \par\kern 2pt\hrule height 0.4pt\kern 3pt%
  \small\raggedright%
}{\par\kern 1pt}
\makeatother

\definecolor{tabRun}{HTML}{E4F4EF}
\newcommand{\ourrow}{\rowcolor{tabRun}}
\newcommand{\sd}[1]{\,{\scriptsize$\pm$#1}}
\newcommand{\supp}[1]{Supp.~\ref{#1}}

\newsavebox{\fitbox}
\newdimen\fitpad
\NewDocumentEnvironment{fittable}{m m m +b}{%
  \begingroup
  \renewcommand{\arraystretch}{1.10}%
  \setlength{\tabcolsep}{0pt}%
  \sbox{\fitbox}{\begin{tabular}{#3}#4\end{tabular}}%
  \setlength{\fitpad}{\dimexpr(#1-\wd\fitbox)/(2*#2)\relax}%
  \ifdim\fitpad<1.5pt
    \setlength{\tabcolsep}{2.2pt}%
    \resizebox{#1}{!}{\begin{tabular}{#3}#4\end{tabular}}%
  \else
    \ifdim\fitpad>11pt
      \setlength{\tabcolsep}{11pt}%
    \else
      \setlength{\tabcolsep}{\fitpad}%
    \fi
    \begin{tabular}{#3}#4\end{tabular}%
  \fi
  \endgroup
}{}

\newcommand\myshade{85}
\colorlet{myurlcolor}{blue}
\usepackage[pagebackref,breaklinks,colorlinks=true]{hyperref}
\hypersetup{
  citecolor  = myurlcolor!\myshade!black,
  linkcolor  = myurlcolor!\myshade!black,
  urlcolor   = myurlcolor!\myshade!black,
}

\AtBeginDocument{%
  \addtolength\abovedisplayskip{-0.2\baselineskip}%
  \addtolength\belowdisplayskip{-0.2\baselineskip}%
  \addtolength\abovedisplayshortskip{-0.2\baselineskip}%
  \addtolength\belowdisplayshortskip{-0.2\baselineskip}%
}

\title{RoT-WAM: Refinement of Transitions for World--Action Models}

\author{%
  Chao Gao\thanks{Corresponding author: \texttt{gchao0625@gmail.com}.}\hspace{0.35em}\quad Siqiao Xue\quad Haoyu Guo\quad Fan Zhou
}

\begin{document}
\raggedbottom
\maketitle
\vspace{0.1em}
% sections/00_teaser.tex
\begin{center}
\captionsetup{type=figure,hypcap=false}
\includegraphics[width=\textwidth]{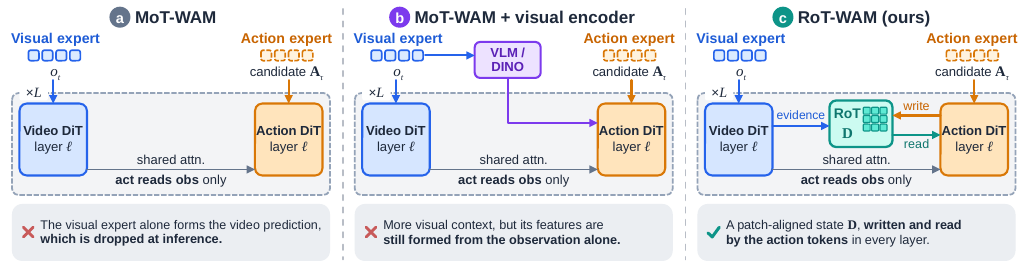}
\captionof{figure}{How predictive information reaches the policy. (a)~MoT-WAM: the visual expert predicts future video during training only; at inference, the action tokens read static observation features through appearance-based attention. (b)~An external visual encoder (\eg, a VLM or DINO) enriches these features but leaves the action-to-patch attention path unchanged. (c)~RoT-WAM: in every layer of the action expert, the action tokens write into a patch-aligned transition state $\mathbf D$ through their attention to the patches and read $\mathbf D$ back as a bias on that attention and as a pooled residual; only the noisy action chunk $\mathbf A_\tau$ is denoised.}
\label{fig:teaser}
\captionsetup{hypcap=true}
\end{center}

\vspace{0.8em}
\begin{abstract}
World--action models (WAMs) train a robot policy jointly with a prediction of how the scene will change.
In Mixture-of-Transformers (MoT) WAMs such as FastWAM, this prediction is detached from the policy: a visual expert predicts future frames without reading the actions and this prediction is discarded at test time, so the action expert attends to cached observation features by appearance alone.
We propose \emph{Refinement of Transitions} (RoT), which couples the prediction with the policy's attention.
RoT keeps a \emph{transition state} with one token per observation patch inside the action expert.
Layer by layer within each forward pass, the action tokens write into this state through their action-to-patch attention and read it back both as a bias on that attention and as a pooled residual.
In place of video generation, a linear head on the final state regresses the per-patch latent change of the backbone's frozen VAE, supervising the state with scene change rather than appearance.
Without robot-policy pretraining, RoT-WAM outperforms a matched MoT-WAM by 5.0 points with LingBot-Video-1.3B and 5.4 points with Wan2.2-TI2V-5B on LIBERO-Plus, and by 4.3 points on bimanual RoboTwin~2.0, while achieving comparable performance on LIBERO.
Ablation studies show that leaving the state unread, removing the bias, writing it without the action tokens, breaking its patch alignment, or supervising appearance instead of change each forfeits most of the gain.
The state forms at the first denoising step from the task context and current views, while the chunk being denoised adds its motion direction; a single RoT-WAM step outperforms MoT-WAM at every tested step count on LIBERO-Plus.
Code and checkpoints are available on \href{https://github.com/gchao0625/RoT-WAM}{GitHub}.
\end{abstract}

\section{Introduction}
\label{sec:intro}

World--action models (WAMs) train a robot policy together with a model of how the scene changes~\cite{fastwam,sgwam}.
FastWAM~\cite{fastwam} couples a video diffusion Transformer (the visual expert) with an action diffusion Transformer (the action expert) in a Mixture-of-Transformers (MoT)~\cite{mot} and trains them with action and video-generation losses (Fig.~\ref{fig:teaser}a); we call this design MoT-WAM.
At inference, the visual expert encodes the observation once per planning call, and the action expert denoises an action chunk by attending to these cached features.
Such policies nearly saturate LIBERO~\cite{libero} but degrade under distribution shift: the reported FastWAM falls from 97.60\% on LIBERO to 51.50\% on LIBERO-Plus~\cite{liberoplus,wamrobustness}, and our stronger MoT-WAM from 96.68\% to 75.53\% (Tables~\ref{tab:backbone-transfer} and~\ref{tab:supp-suites}, respectively).

The action expert perceives the scene only through its action-to-patch attention, whose keys are computed once from the current observation.
Nothing in this attention anticipates where the scene is about to change.
The visual expert predicts future video without reading the action tokens, and FastWAM discards this prediction at test time~\cite{fastwam}; it shapes shared features during training, but test-time action attention remains independent of any prediction.
The Faster-WAM of Zhao \etal~\cite{fasterwam} and ForeWAM~\cite{forewam} compute future features at test time, yet still within the visual expert and independently of the actions, while extra encoders~\cite{oquab2024dinov2,tschannen2025siglip2} enrich appearance only (Fig.~\ref{fig:teaser}b).
We call such predictions \emph{policy-detached}.
We hypothesize that this detachment widens the robustness gap: appearance locates the relevant patches well in familiar scenes, but under distribution shift, a prediction of where the scene is about to change is a more reliable cue.

We therefore couple the prediction with the policy's attention.
\emph{Refinement of Transitions} (RoT; Fig.~\ref{fig:teaser}c) adds to the action expert a \emph{transition state} with one token per observation patch.
In every layer, each patch gathers the codes of the action tokens attending to it, and the action tokens read the state back as a bias on the same attention logits and as a pooled residual.
Each layer thus updates the state from the attention and the attention from the state; we call this layer-wise coupling refinement.
A \emph{transition loss} supervises the last state with the per-patch change of the backbone's frozen VAE latent over the chunk, so the signal is change rather than the static appearance the policy already sees.
Since the action tokens have read the instruction, proprioception, and views in earlier layers, the state can predict this change at the first denoising step, while the chunk is still noise; the candidate chunk then adds its motion direction.
Prior policies that form predictions inside the action branch use a few unaligned future tokens~\cite{flare} or denoise an extra future variable with the actions~\cite{evoscene}.
RoT instead keeps the state on the patch grid and feeds it back as an attention bias, with no video generation, external visual teacher, or extra variable to denoise.

Without robot-policy pretraining, RoT-WAM raises LIBERO-Plus success from 75.53\% to 80.56\% with LingBot-Video-1.3B~\cite{lingbotvideo} (means over three runs), gaining 4.3--5.7 points in every task suite, and adds 5.4 points with the general-purpose Wan2.2-TI2V-5B~\cite{wan22}, while staying on par on LIBERO.
On bimanual RoboTwin~2.0~\cite{robotwin2}, it improves average success by 4.3 points, and by 4.8 points in randomized scenes unseen in training.
The state width was chosen once, by in-distribution LIBERO success on the first LingBot-Video-1.3B seed, and the full design transfers without re-tuning to the remaining seeds, Wan2.2-TI2V-5B, and RoboTwin~2.0.

Ablations within the same 47M-parameter pathway (Table~\ref{tab:ablation}) show that leaving the state unread, reading it without the attention bias, writing it without the action tokens, breaking its patch alignment, or supervising future appearance instead of change each leaves LIBERO-Plus at most 2 points above MoT-WAM; under camera perturbations, breaking the alignment costs 13--19 points (Table~\ref{tab:supp-categories}).
These controls suggest that auxiliary supervision or additional capacity alone cannot explain the improvement.
Separately, reusing the state computed at the first denoising step throughout subsequent steps retains the performance gain.
Our contributions are:
\vspace{-3pt}
\begin{itemize}
  \item \textbf{Refinement of Transitions.} A patch-aligned transition state that every layer of the action expert writes through its attention and reads back as a bias on that attention, supervised by the change of the backbone's own VAE latent in place of video generation (Sec.~\ref{sec:method}).
  \item \textbf{What makes a prediction useful to the policy.} Controlled interventions show that the state improves robustness when the action tokens write it on the patch grid, the attention reads it back through the bias, and the supervision targets change rather than appearance (Sec.~\ref{sec:mechanism-experiments}).
  \item \textbf{Robust, single-step WAMs.} One fixed design improves a matched MoT-WAM on two video backbones and two benchmarks, and one RoT-WAM step outperforms multi-step MoT-WAM on LIBERO-Plus at lower latency (Secs.~\ref{sec:main-results} and~\ref{sec:cost-experiments}).
\end{itemize}

\section{Related work}
\label{sec:related}

\paragraph{Predictive information in robot policies.}
Many robot policies incorporate visual foresight: they plan over generated videos~\cite{unipi}, predict point tracks or optical flow~\cite{atm,track2act,im2flow2act}, pretrain on video generation~\cite{gr1,gr2}, condition on pretrained video features~\cite{vpp}, or jointly diffuse video and actions~\cite{uwm,uva}.
WAMs such as FastWAM~\cite{fastwam} couple a video DiT with an action DiT via MoT~\cite{mot} and discard the video branch at inference.
Subsequent WAMs vary \emph{what} to predict, including motion, depth, and semantics~\cite{dreamwam}, future VAE or DINOv3 features~\cite{stwam}, frozen V-JEPA latents~\cite{vlajepa,pave}, or internal representations~\cite{sgwam,beingh07,flare}.
Table~\ref{tab:design} instead groups prior methods by \emph{how} the prediction reaches the policy.
Training-only designs drop it at test time; inference-time designs compute future visual features once in the visual expert~\cite{fasterwam,imagewam,forewam,rift}, jointly denoise future latents with the actions~\cite{lingbotva,evoscene}, or update a few compact future tokens in the policy~\cite{flare}.
RoT-WAM runs no visual rollout and denoises no extra variable: the action tokens write and read its patch-aligned state in every layer, supervised by latent change rather than future features.

\begin{table}[t]
  \centering
  \caption{How predictive information reaches the policy. At inference: the policy consumes the prediction at test time; Action-written: the action tokens write it inside the action expert, from the task context and, during denoising, the candidate; Patch-aligned: it is laid out on the observation patch grid; --: not applicable. Groups (a)--(c) of Table~\ref{tab:ablation} break each property in turn. EvoScene denoises future states jointly with the actions.}
  \label{tab:design}
  \footnotesize
  \begin{fittable}{\columnwidth}{4}{lccc}
    \toprule
    Method & At inference & Action-written & Patch-aligned \\
    \midrule
    FastWAM~\cite{fastwam}, UWM~\cite{uwm} & \textcolor{black!35}{$\times$} & \textcolor{black!35}{--} & \textcolor{black!35}{--} \\
    ST-WAM~\cite{stwam}, LAPA~\cite{lapa} & \textcolor{black!35}{$\times$} & \textcolor{black!35}{--} & \textcolor{black!35}{--} \\
    VLA-JEPA~\cite{vlajepa} & \textcolor{black!35}{$\times$} & \textcolor{black!35}{--} & \textcolor{black!35}{--} \\
    LAWA~\cite{lawa} & $\checkmark$ & \textcolor{black!35}{$\times$} & \textcolor{black!35}{$\times$} \\
    ForeWAM~\cite{forewam} & $\checkmark$ & \textcolor{black!35}{$\times$} & $\checkmark$ \\
    Faster-WAM (Zhao \etal)~\cite{fasterwam} & $\checkmark$ & \textcolor{black!35}{$\times$} & $\checkmark$ \\
    FLARE~\cite{flare}, EvoScene~\cite{evoscene} & $\checkmark$ & $\checkmark$ & \textcolor{black!35}{$\times$} \\
    \ourrow RoT-WAM (ours) & $\checkmark$ & $\checkmark$ & $\checkmark$ \\
    \bottomrule
  \end{fittable}
\end{table}

\paragraph{Cross-modal interaction and latent actions.}
Beyond the shared self-attention of MoT, video--action policies exchange information through register tokens~\cite{uwm}, bridge attention between diffusion branches~\cite{covar}, or compact future queries~\cite{flare}.
Perceiver bottlenecks~\cite{jaegle2021perceiver} compress spatial features into a few unaligned latents, and register tokens~\cite{darcet2024registers} add global tokens beside the patches; neither keeps a per-patch state.
RoT keeps one token per patch, so the spatial attention of the action expert places both the write and the read on the patch grid, and the backbone's own latent change supervises each token (Table~\ref{tab:ablation}c,e).
Latent action models~\cite{lapa,bruce2024genie,igor} address the inverse problem, inferring compact latent actions between frames for pretraining; RoT addresses the forward problem inside the policy, predicting the per-patch change expected over the chunk.

\section{Method}
\label{sec:method}

\begin{figure}[t]
  \centering
  \includegraphics[width=\linewidth]{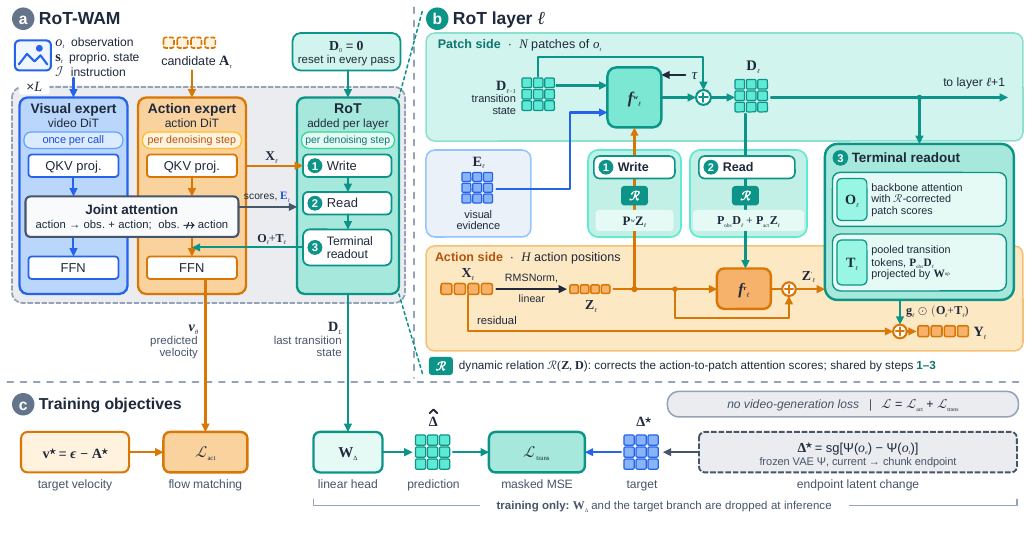}
  \caption{Overview of RoT-WAM. (a)~The visual expert encodes the observation once per planning call; in every layer of the action expert, a RoT module beside the joint attention takes the base scores and the cached evidence $\mathbf E_\ell$, updates the transition state $\mathbf D$ (reset to $\mathbf D_0=\mathbf 0$ in each pass), and returns its output to the residual stream. (b)~Inside layer $\ell$: write (Eq.~\eqref{eq:write}), read (Eq.~\eqref{eq:read}), and terminal readout (Eq.~\eqref{eq:terminal}), all weighted by the biased scores of Eq.~\eqref{eq:relation}. (c)~Flow matching trains the actions ($\mathcal L_{\mathrm{act}}$), and a linear head $\mathbf W_\Delta$ maps $\mathbf D_L$ to the per-patch VAE latent change ($\mathcal L_{\mathrm{trans}}$), replacing video generation.}
  \label{fig:overview}
\end{figure}

RoT-WAM keeps the cached observation features of MoT-WAM and adds a per-patch \emph{transition state} to the action expert.
Every layer writes and reads this state through its action-to-patch attention (Sec.~\ref{sec:refinement}), and the backbone's VAE latent change over the chunk supervises it (Sec.~\ref{sec:supervision}; Fig.~\ref{fig:overview}).

\subsection{Background: MoT-WAM}
\label{sec:setup}

At planning time $t$, the policy generates a chunk $\mathbf A$ of $H$ actions from the context $\mathcal C_t=(o_t,\mathbf s_t,\mathcal I)$: the current observation, proprioceptive state, and instruction.
We train a vector field $v_\theta$ with flow matching~\cite{lipman2023flow}.
Given a demonstrated chunk $\mathbf A^\star$, Gaussian noise $\boldsymbol\epsilon$, and a flow time $\tau\in[0,1]$, the corrupted chunk and its target velocity are
\begin{equation}
\mathbf A_\tau=(1-\tau)\,\mathbf A^\star+\tau\,\boldsymbol\epsilon,
\qquad
\mathbf v^\star=\boldsymbol\epsilon-\mathbf A^\star.
\label{eq:action-path}
\end{equation}
The action loss $\mathcal L_{\mathrm{act}}$ is a time-weighted, masked mean squared error between $v_\theta(\mathbf A_\tau,\tau\mid\mathcal C_t)$ and $\mathbf v^\star$ (Eq.~\eqref{eq:supp-action-loss}).
At inference, an Euler solver integrates $v_\theta$ from $\tau=1$ to $\tau=0$; each denoising step is one forward pass of the action expert on the current noisy chunk, the \emph{candidate} $\mathbf A_\tau$.

In FastWAM~\cite{fastwam}, the visual and action experts have separate weights but attend over one joint token sequence~\cite{mot}.
Training minimizes $\mathcal L_{\mathrm{act}}+\lambda_{\mathrm{vid}}\mathcal L_{\mathrm{vid}}$ ($\lambda_{\mathrm{vid}}=1$), where $\mathcal L_{\mathrm{vid}}$ is a flow-matching loss on future-video latents; we call this baseline MoT-WAM.
Observation tokens read conditioning tokens (instruction and proprioception) but not action or future-video tokens, and future-video tokens do not read action tokens.
The keys $\mathbf K_\ell$, values $\mathbf V_\ell$, and hidden features of the visual expert thus do not depend on $\mathbf A_\tau$; we call them the \emph{observation features} and compute them once per planning call.
The action expert sees the scene only by attending to these features, whose keys come from the observation alone, so no prediction enters its attention at test time.

\subsection{Write--read refinement with a transition state}
\label{sec:refinement}

\paragraph{Token sets.}
RoT couples a prediction to this attention in both directions: the attention decides which action tokens write to each patch, and the prediction biases the attention.
In every layer $\ell=1,\dots,L$, it uses three token sets of width $d_{\mathrm r}$ (Fig.~\ref{fig:overview}b).
The visual \emph{evidence} $\mathbf E_\ell\in\mathbb R^{N\times d_{\mathrm r}}$ is a linear map of the RMS-normalized layer-$\ell$ features of the visual expert for the $N$ observation patches, cached with $\mathbf K_\ell$ and $\mathbf V_\ell$.
The \emph{action code} $\mathbf Z_\ell\in\mathbb R^{H\times d_{\mathrm r}}$ is a linear map of the RMS-normalized action tokens $\mathbf X_\ell\in\mathbb R^{H\times d_{\mathrm A}}$ entering the layer.
The \emph{transition state} $\mathbf D_\ell\in\mathbb R^{N\times d_{\mathrm r}}$ holds one token per observation patch; it starts from $\mathbf D_0=\mathbf 0$ in every forward pass and is updated residually across layers, refining the prediction over the depth of the action expert.
On the patch grid, the attention that reads the scene also writes and reads the prediction, and the token--patch correspondence is fixed by construction, so it holds under any viewpoint.

\paragraph{Attention bias.}
The backbone scores action queries against patch keys, $\mathbf S^{\mathrm{base}}_{\mathrm{obs}}\in\mathbb R^{H\times N}$, and against action keys, $\mathbf S_{\mathrm{act}}\in\mathbb R^{H\times H}$.
RoT adds to the action-to-patch logits a shared bilinear term of the action code and the state, the \emph{dynamic relation} $\mathcal R(\mathbf Z,\mathbf D)$, which acts as an attention bias:
\begin{equation}
\begin{aligned}
\mathbf S_{\mathrm{obs}}(\mathbf Z,\mathbf D)&=\mathbf S^{\mathrm{base}}_{\mathrm{obs}}+\mathcal R(\mathbf Z,\mathbf D),\\
\mathcal R(\mathbf Z,\mathbf D)&=\gamma^{\mathrm S}\,\frac{\bar{\mathbf Z}\mathbf W^{\mathrm q}\big(\bar{\mathbf D}\mathbf W^{\mathrm k}\big)^{\top}}{\sqrt{d_{\mathrm r}}},\\
\big[\mathbf P_{\mathrm{obs}}\,\big|\,\mathbf P_{\mathrm{act}}\big](\mathbf Z,\mathbf D)&=\operatorname{softmax}\big(\big[\mathbf S_{\mathrm{obs}}\,\big|\,\mathbf S_{\mathrm{act}}\big]\big),
\end{aligned}
\label{eq:relation}
\end{equation}
where $\bar{\cdot}$ denotes RMS normalization, $\mathbf W^{\mathrm q},\mathbf W^{\mathrm k}\in\mathbb R^{d_{\mathrm r}\times d_{\mathrm r}}$, $\gamma^{\mathrm S}$ is a $\tanh$ gate initialized to zero, and $[\cdot\,|\,\cdot]$ concatenates along the keys so the softmax runs jointly over the $N+H$ keys of each action position.
The same $\mathcal R$ is evaluated on the latest $(\mathbf Z,\mathbf D)$ in the write, read, and readout, per head over column groups (Eqs.~\eqref{eq:supp-relation} and~\eqref{eq:supp-messages}).

\paragraph{Write.}
Each patch collects the action codes $\mathbf Z_\ell$ that attend to it, and a gated cell $f^{\mathrm w}_\ell$ updates its transition token from its evidence $\mathbf E_\ell$, its previous value $\mathbf D_{\ell-1}$, this message, and the flow time $\tau$:
\begin{equation}
\begin{aligned}
\mathbf D_\ell&=\mathbf D_{\ell-1}+f^{\mathrm w}_\ell\big(\mathbf E_\ell,\ \mathbf D_{\ell-1},\ \mathbf P^{\mathrm w}\mathbf Z_\ell,\ \tau\big),\\
\mathbf P^{\mathrm w}&=\operatorname{softmax}\big(\mathbf S_{\mathrm{obs}}(\mathbf Z_\ell,\mathbf D_{\ell-1})^{\top}\big)\in\mathbb R^{N\times H}.
\end{aligned}
\label{eq:write}
\end{equation}
Unlike Eq.~\eqref{eq:relation}, $\mathbf P^{\mathrm w}$ normalizes the transposed scores over the $H$ action positions of each patch, so the attention determines which codes each patch receives, while every patch receives a message of unit total weight.
Even at $\tau=1$, where $\mathbf A_1$ is pure noise, the action tokens $\mathbf X_\ell$ already carry the instruction, proprioception, and observation features from earlier layers; as the target of Sec.~\ref{sec:supervision} does not depend on $\tau$, the write at $\tau=1$ learns the change expected from this context, which later candidates sharpen.

\paragraph{Read and terminal readout.}
The state returns to the full-width action stream $\mathbf X_\ell$ in two steps, so that $\mathbf D_\ell$ changes both \emph{where} the layer attends and \emph{what} it reads out.
First, each action position updates $\mathbf Z_\ell$ from the newly written $\mathbf D_\ell$ and the other action positions:
\begin{equation}
\mathbf Z'_\ell=\mathbf Z_\ell+f^{\mathrm r}_\ell\big(\mathbf Z_\ell,\ \mathbf P_{\mathrm{obs}}\mathbf D_\ell+\mathbf P_{\mathrm{act}}\mathbf Z_\ell\big),
\label{eq:read}
\end{equation}
with $\mathbf P_{\mathrm{obs}}$ and $\mathbf P_{\mathrm{act}}$ evaluated at $(\mathbf Z_\ell,\mathbf D_\ell)$, so $\mathbf Z'_\ell$ incorporates $\mathbf D_\ell$ when refreshing $\mathbf S_{\mathrm{obs}}(\mathbf Z'_\ell,\mathbf D_\ell)$.
Second, since the observation values $\mathbf V_\ell$ do not depend on $\mathbf D_\ell$, the \emph{terminal readout} runs the backbone's attention with the refreshed scores $\mathbf S_{\mathrm{obs}}(\mathbf Z'_\ell,\mathbf D_\ell)$ to obtain $\mathbf O_\ell$, and adds a projected readout $\mathbf T_\ell$ of $\mathbf D_\ell$ pooled with the same patch weights:
\begin{equation}
\begin{aligned}
\mathbf Y_\ell&=\mathbf X_\ell+\mathbf g_\ell\odot\big(\mathbf O_\ell+\mathbf T_\ell\big),\\
\mathbf T_\ell&=\gamma^{\mathrm V}_\ell\,\mathbf P_{\mathrm{obs}}(\mathbf Z'_\ell,\mathbf D_\ell)\,\mathbf D_\ell\mathbf W^{\mathrm{up}}_\ell.
\end{aligned}
\label{eq:terminal}
\end{equation}
Here $\mathbf g_\ell$ is the backbone's residual gate and $\gamma^{\mathrm V}_\ell$ a zero-initialized $\tanh$ gate.
With $\gamma^{\mathrm V}_\ell=\gamma^{\mathrm S}=0$ at initialization, each RoT layer starts from the exact MoT computation (Alg.~\ref{alg:rot-layer}; \supp{sec:supp-method}).

\subsection{Latent-change supervision}
\label{sec:supervision}

The last transition state $\mathbf D_L$ is trained to predict the visual change over the $H$-action chunk (Fig.~\ref{fig:loss}).
Let $o_e$ be the observation after the last valid action of the chunk, so that the target spans the $H$ actions generated by each denoising pass (execution runs the first ten, as in FastWAM~\cite{fastwam}), and let $\Psi(\cdot)\in\mathbb R^{N\times d_\Delta}$ be the backbone's frozen VAE encoding, standardized and patchified onto the $N$-patch grid.
A linear head $\mathbf W_\Delta$ predicts the change from $\mathbf D_L$ ($\operatorname{sg}$: stop-gradient):
\begin{equation}
\boldsymbol\Delta^\star=\operatorname{sg}\big[\Psi(o_e)-\Psi(o_t)\big],
\qquad
\widehat{\boldsymbol\Delta}=\mathbf D_L\mathbf W_\Delta.
\label{eq:transition-target}
\end{equation}
Predicting the relative target $\boldsymbol\Delta^\star$ rather than $\Psi(o_e)$ removes the static appearance already visible in $o_t$, training both the state and, via the bias, the attention on what the chunk alters.
As $\Psi$ is the backbone's own autoencoder, $\boldsymbol\Delta^\star$ lies in the latent space the visual expert models, with no extra visual teacher.
The \emph{transition loss}, a mean squared error over chunks with a valid endpoint observation, replaces the video loss of MoT-WAM:
\begin{equation}
\mathcal L=\mathcal L_{\mathrm{act}}+\mathcal L_{\mathrm{trans}},
\qquad
\mathcal L_{\mathrm{trans}}=\operatorname{MSE}_{\mathrm{valid}}\big(\widehat{\boldsymbol\Delta},\,\boldsymbol\Delta^\star\big).
\label{eq:objective}
\end{equation}
Both experts and the RoT modules are trained end to end.

\paragraph{Inference.}
At each denoising step, the action expert rebuilds $\mathbf D_1,\dots,\mathbf D_L$ from $\mathbf D_0=\mathbf 0$ with the cached $\{\mathbf K_\ell,\mathbf V_\ell,\mathbf E_\ell\}_{\ell=1}^{L}$ and the current candidate $\mathbf A_\tau$; step-1 caching instead reuses the states written at $\tau=1$ (Sec.~\ref{sec:cost-experiments}).

\section{Experiments}
\label{sec:experiments}

\subsection{Experimental setup}
\label{sec:exp-setup}

\paragraph{Benchmarks.}
We train on LIBERO~\cite{libero} and evaluate on its four suites (2,000 episodes); the same policies are evaluated zero-shot on all 10,030 cases of LIBERO-Plus~\cite{liberoplus}, which perturb the camera, robot initial state, language, lighting, background, sensor noise, and layout.
On RoboTwin~2.0~\cite{robotwin2}, we follow its clean protocol: one multi-task policy is trained on clean demonstrations of all 50 bimanual tasks and evaluated with 100 trials per task in clean (C2C) and randomized (C2R) scenes, testing distribution shift on a second embodiment.
The visual expert is the embodied LingBot-Video-1.3B~\cite{lingbotvideo} and, for transfer, the general-purpose Wan2.2-TI2V-5B~\cite{wan22}.

\begin{table}[t]
  \centering
  \caption{LIBERO-Plus success rates (\%) per perturbation category. External rows, Agg.\ included, are as reported in prior work. Ours: mean\,$\pm$\,std over three runs with image augmentation (\supp{sec:supp-protocol}); Agg.\ pools all 10,030 cases. P.T.: robot-policy pretraining; Param.: billions ($^{*}$estimated). Shaded: matched runs (LingBot-Video-1.3B); bold: the better of the two.}
  \label{tab:liberoplus-main}
  \footnotesize
  \begin{fittable}{\textwidth}{12}{llccrrrrrrrr}
    \toprule
    Type & Method & P.T. & Param. & Camera & Robot & Lang. & Light & Backgr. & Noise & Layout & Agg. \\
    \midrule
    \textbf{VLA} & $\pi_0$~\cite{pi0} & $\checkmark$ & 3.3B & 13.80 & 6.00 & 58.80 & 85.00 & 81.40 & 79.00 & 68.90 & 53.60 \\
     & VLA-JEPA~\cite{vlajepa} & $\checkmark$ & 2.4B & 40.30 & 55.70 & 72.90 & 88.20 & 70.50 & 38.20 & 74.60 & 62.90 \\
     & OpenVLA-OFT~\cite{openvlaoft} & $\times$ & 7.5B & 56.40 & 31.90 & 79.50 & 88.70 & 93.30 & 75.80 & 74.20 & 69.60 \\
     & $\pi_{0.5}$~\cite{pi05} & $\checkmark$ & 3.3B & 78.40 & 73.60 & 80.80 & 96.20 & 94.10 & 89.00 & 84.50 & 84.40 \\
     & Qwen-RobotManip~\cite{qwenrobotmanip} & $\checkmark$ & 4.7B$^{*}$ & 87.20 & 75.50 & 85.60 & 96.60 & 97.70 & 97.70 & 87.30 & 89.00 \\
    \midrule
    \textbf{WAM} & FastWAM~\cite{fastwam,wamrobustness} & $\times$ & 6B & 16.40 & 44.50 & 68.90 & 78.20 & 53.70 & 37.70 & 60.70 & 51.50 \\
     & OpenWAM-$\alpha$~\cite{openwam} & $\checkmark$ & 6B & 33.80 & 76.10 & 88.00 & 97.00 & 87.10 & 39.80 & 77.50 & 69.20 \\
     & ST-WAM~\cite{stwam} & $\times$ & 7B & 55.40 & 60.10 & 79.30 & 93.00 & 74.20 & 79.50 & 74.30 & 72.80 \\
     & SG-WAM~\cite{sgwam} & $\times$ & 0.9B & 58.60 & 48.90 & 81.40 & 89.80 & 86.10 & 80.70 & 74.20 & 73.00 \\
     & Faster-WAM (Zhao \etal)~\cite{fasterwam} & $\times$ & 5.5B & 53.80 & 71.60 & 94.70 & 96.30 & 61.30 & 63.60 & 79.10 & 73.60 \\
     & LAWA~\cite{lawa} & $\times$ & -- & 69.20 & 66.70 & 62.80 & 96.20 & 64.50 & 85.50 & 78.60 & 74.40 \\
     & ForeWAM~\cite{forewam} & $\times$ & 1.5B & 61.70 & 56.80 & 85.10 & 95.80 & 76.50 & 89.10 & 83.00 & 77.60 \\
     & Faster-WAM (Ma \etal)~\cite{fasterwamdot} & $\times$ & 5.1B & 76.50 & 58.30 & 90.90 & 94.20 & 60.70 & 84.60 & 81.70 & 78.30 \\
     & GE-Act~\cite{geact} & $\checkmark$ & 2.2B & 60.70 & 77.00 & 77.40 & 95.80 & 86.00 & 90.90 & 80.20 & 80.30 \\
     & Being-H0.7~\cite{beingh07} & $\checkmark$ & 3B & 82.00 & 59.00 & 82.80 & 97.80 & 90.00 & 93.50 & 88.50 & 82.10 \\
     & Cosmos Policy~\cite{cosmospolicy} & $\times$ & 2B & 75.80 & 63.30 & 81.70 & 96.50 & 88.90 & 92.70 & 82.20 & 82.20 \\
     & ImageWAM~\cite{imagewam} (FLUX.2 4B) & $\times$ & 4.5B & 80.80 & 50.30 & 91.40 & 98.10 & 85.50 & 93.80 & 80.50 & 83.10 \\
    \cmidrule{1-12}
    \ourrow & MoT-WAM & $\times$ & 1.9B & 77.38\sd{1.28} & 37.35\sd{0.68} & 82.22\sd{1.40} & 90.95\sd{0.82} & 69.24\sd{1.44} & 93.40\sd{2.16} & 79.78\sd{1.39} & 75.53\sd{0.35} \\
    \ourrow & RoT-WAM & $\times$ & 1.9B & \textbf{85.18}\sd{1.36} & \textbf{45.20}\sd{0.80} & \textbf{91.06}\sd{0.64} & \textbf{95.18}\sd{0.23} & \textbf{72.18}\sd{3.45} & \textbf{95.29}\sd{0.48} & \textbf{80.57}\sd{1.35} & \textbf{80.56}\sd{0.62} \\
     & $\Delta$ & & & $+7.80$ & $+7.85$ & $+8.84$ & $+4.23$ & $+2.94$ & $+1.89$ & $+0.79$ & $+5.03$ \\
    \bottomrule
  \end{fittable}
\end{table}

\paragraph{Matched baseline and protocol.}
MoT-WAM uses the MoT architecture of FastWAM~\cite{fastwam} with the action and video-generation losses.
It shares initialization, data, image augmentation, optimizer, and evaluation with RoT-WAM, isolating the effect of RoT.
We select the state width $d_{\mathrm r}=256$ by in-distribution LIBERO success on the first LingBot-Video-1.3B run (\supp{sec:supp-width}) and keep it, with the rest of the design, for the other seeds, Wan2.2, and RoboTwin~2.0.
Matched LingBot-Video-1.3B models are trained with three seeds (mean\,$\pm$\,std); across the three runs, LIBERO-Plus varies by 0.65 (MoT-WAM) and 1.21 points (RoT-WAM).
Ablations, paired tests over the 40 LIBERO-Plus tasks, the probe, and latency use the first matched run, where RoT-WAM leads by 5.60 points (\supp{sec:supp-protocol}); as ablations are single runs, we treat differences within the seed range as ties.

\subsection{Main results}
\label{sec:main-results}

\paragraph{LIBERO and LIBERO-Plus.}
RoT-WAM improves LIBERO-Plus from 75.53\% to 80.56\% (+5.03 points); its worst run exceeds the best MoT-WAM run by 4.09 points (79.87\% vs.\ 75.78\%; \supp{sec:supp-suites}).
Every task suite gains 4.34--5.67 points (Table~\ref{tab:supp-suites}), and the paired gain over the 40 tasks is significant (Wilcoxon $p=0.006$; Table~\ref{tab:supp-tests}).
The gain is largest where the test scenes depart from training.
On LIBERO, the two models are on par (97.38\%\sd{0.30} vs.\ 96.68\%\sd{0.38}), whereas on LIBERO-Plus the mean rises in every perturbation category, most for language (+8.84), robot initial state (+7.85), and camera (+7.80); the background, noise, and layout gains lie within seed variation.
Among WAMs without robot pretraining in Table~\ref{tab:liberoplus-main}, only Cosmos Policy and ImageWAM exceed RoT-WAM; we evaluate RoT as an add-on to the matched baseline, not at the system level.

\begin{table}[t]
  \centering
  \caption{RoboTwin~2.0 success rates (\%) under the clean protocol. C2R: Clean2Random; C2C: Clean2Clean; Avg.: their mean. External rows: as reported in prior work and the clean-protocol leaderboard~\cite{robotwinleaderboard}, which mix multi-task and single-task training. P.T., Param., shading, and bold as in Table~\ref{tab:liberoplus-main}.}
  \label{tab:robotwin-main}
  \footnotesize
  \begin{fittable}{\columnwidth}{7}{llccrrr}
    \toprule
    Type & Method & P.T. & Param. & C2R & C2C & Avg. \\
    \midrule
    \textbf{VLA} & $\pi_0$~\cite{pi0} & $\checkmark$ & 3.3B & 16.34 & 46.42 & 31.38 \\
     & Discrete Forcing~\cite{discreteforcing} & $\times$ & 1.5B & 11.20 & 59.32 & 35.26 \\
     & Xiaomi-Robotics-0~\cite{xiaomirobotics0} & $\checkmark$ & 4.7B & 18.20 & 62.90 & 40.55 \\
     & X-VLA~\cite{xvla} & $\checkmark$ & 0.9B & 20.90 & 68.00 & 44.45 \\
     & $\pi_{0.5}$~\cite{pi05} & $\checkmark$ & 3.3B & 46.00 & 70.70 & 58.35 \\
     & GigaBrain-0.7~\cite{gigabrain07} & $\checkmark$ & 3.5B & 67.90 & 66.80 & 67.35 \\
    \midrule
    \textbf{WAM} & AHA-WAM~\cite{ahawam} & $\times$ & 7.3B & 3.20 & 64.30 & 33.75 \\
     & Faster-WAM (Ma \etal)~\cite{fasterwamdot} & $\times$ & 5.1B & 2.20 & 68.60 & 35.40 \\
     & FastWAM~\cite{fastwam} & $\times$ & 6B & 1.90 & 77.80 & 39.85 \\
     & X-WAM~\cite{xwam} & $\checkmark$ & 6.6B & 25.80 & 70.00 & 47.90 \\
    \cmidrule{1-7}
    \ourrow & MoT-WAM & $\times$ & 1.9B & 10.52 & 69.72 & 40.12 \\
    \ourrow & RoT-WAM & $\times$ & 1.9B & \textbf{15.30} & \textbf{73.48} & \textbf{44.39} \\
    \bottomrule
  \end{fittable}
\end{table}

\paragraph{Bimanual manipulation.}
On RoboTwin~2.0 (Table~\ref{tab:robotwin-main}), RoT-WAM raises Avg.\ from 40.12\% to 44.39\% (+4.27), with C2R rising from 10.52\% to 15.30\%; across the 50 tasks, it wins 31 vs.\ 13 in C2R and 33 vs.\ 11 in C2C (Holm sign tests, $p=0.0096$ and $0.0025$).
Its C2R is the highest among WAMs without robot pretraining in Table~\ref{tab:robotwin-main}; \supp{sec:supp-fastwam} compares our MoT-WAM with the reported FastWAM per setting.

\paragraph{Transfer to a general-purpose video backbone.}
\label{sec:backbone-experiments}
On Wan2.2-TI2V-5B~\cite{wan22}, our matched MoT-WAM adds training-time image augmentation to the reported FastWAM recipe and reaches 59.95\% on LIBERO-Plus, against the reported 51.50\% (Table~\ref{tab:backbone-transfer}, \supp{sec:supp-fastwam}).
On this stronger baseline, RoT-WAM, with Wan's own VAE and $d_{\mathrm r}=256$, adds 5.44 points on LIBERO-Plus, in line with its +5.03 on LingBot-Video-1.3B, and 1.30 points on LIBERO at ten denoising steps.

\subsection{Ablations}
\label{sec:mechanism-experiments}

\paragraph{The state helps when it biases attention.}
Supervising the state without reading it back (\emph{not read}), \ie, MoT with the same write pathway and supervision, gives 76.47\% on LIBERO-Plus, close to MoT-WAM (75.13\%; Table~\ref{tab:ablation}a).
Reading it with $\mathcal R=0$, so that the write, read, and readout are weighted by the appearance scores $\mathbf S^{\mathrm{base}}_{\mathrm{obs}}$ alone, keeps LIBERO at 97.40\% but lowers LIBERO-Plus to 72.75\%.
With the bias, the state reaches 80.73\%: it helps once it can shift the attention that pools it (Eq.~\eqref{eq:terminal}), with task-level $p=0.10$ against \emph{not read} (interval $[0.8,8.2]$; Table~\ref{tab:supp-tests}).

\paragraph{Action tokens write the state from the task context.}
In \emph{observation only} (Table~\ref{tab:ablation}b), a constant vector replaces the action code $\mathbf Z_\ell$ in the write, so $\mathbf D_\ell$ follows the evidence $\mathbf E_\ell$ alone, whose visual-expert features have read the views, instruction, and proprioception; LIBERO-Plus stays at 74.91\%.
In \emph{pure-noise actions}, a parallel pass of the action expert on Gaussian noise at $\tau=1$ writes the state that the main pass reads; its action tokens carry no candidate but have read the task context, and their write reaches 79.58\%, 4.67 points above \emph{observation only}.
Writing from the candidate $\mathbf A_\tau$ itself needs no parallel pass and reaches 80.73\%, and reusing its first-step state keeps 80.54\% (\emph{candidate, step 1}).
The action tokens' own write thus carries most of the gain, and the candidate adds about one point; under camera perturbations, however, the first-step state of the chunk being denoised keeps the gain while the pure-noise write loses it (85.18\% vs.\ 77.74\%; Table~\ref{tab:supp-categories}).

\vspace{4pt}
\begin{center}
  \captionsetup{type=table,hypcap=false}
  \captionof{table}{Wan2.2-TI2V-5B backbone (success rates, \%). FastWAM: as reported; MoT-WAM: our matched FastWAM baseline (\supp{sec:supp-fastwam}). Aug.: image augmentation. Shaded: the matched pair; bold: best per column.}
  \label{tab:backbone-transfer}
  \footnotesize
  \begin{fittable}{\columnwidth}{5}{lccrr}
    \toprule
    Method & Aug. & $d_{\mathrm r}$ & LIBERO & LIBERO-Plus \\
    \midrule
    FastWAM~\cite{fastwam,wamrobustness} & $\times$ & -- & 97.60 & 51.50 \\
    \ourrow MoT-WAM & $\checkmark$ & -- & 96.80 & 59.95 \\
    \ourrow RoT-WAM & $\checkmark$ & 256 & \textbf{98.10} & \textbf{65.39} \\
    \bottomrule
  \end{fittable}
  \captionsetup{hypcap=true}
\end{center}
\vspace{2pt}

\begin{table}[t]
\centering
\caption{Ablations on LingBot-Video-1.3B (success rate, \%; first matched run of Table~\ref{tab:liberoplus-main}). Groups (a)--(c) follow the axes of Table~\ref{tab:design} and (d), (e) the supervision; each removes or replaces one part of RoT-WAM (shaded) within its 47M-parameter pathway. (f)~has no transition state (shaded: MoT-WAM); Sec.~\ref{sec:mechanism-experiments}, \supp{sec:supp-protocol}.}
\label{tab:ablation}
\footnotesize
\begin{fittable}{\columnwidth}{3}{lcc}
\toprule
Variant & LIBERO-Plus & LIBERO \\
\midrule
\multicolumn{3}{l}{\textit{(a) At inference: use of the state}} \\
\quad not read & 76.47 & 96.20 \\
\quad read, no bias ($\mathcal R=0$) & 72.75 & 97.40 \\
\ourrow \quad read with bias $\mathcal R$ & 80.73 & 97.35 \\
\midrule
\multicolumn{3}{l}{\textit{(b) Action-written: writer}} \\
\quad observation only & 74.91 & 96.30 \\
\quad pure-noise actions & 79.58 & 96.15 \\
\quad candidate, step 1 & 80.54 & 96.80 \\
\ourrow \quad candidate, all steps & 80.73 & 97.35 \\
\midrule
\multicolumn{3}{l}{\textit{(c) Patch-aligned: per-patch write}} \\
\quad uniform weights & 75.08 & 97.15 \\
\quad permuted patches & 75.10 & 96.85 \\
\quad learnable queries & 77.12 & 96.95 \\
\ourrow \quad action-written patches & 80.73 & 97.35 \\
\midrule
\multicolumn{3}{l}{\textit{(d) Supervision: loss}} \\
\quad none & 71.91 & 94.85 \\
\quad video & 73.79 & 95.95 \\
\quad transition + video & 74.71 & 97.00 \\
\ourrow \quad transition & 80.73 & 97.35 \\
\midrule
\multicolumn{3}{l}{\textit{(e) Supervision: target}} \\
\quad endpoint $\Psi(o_e)$ & 75.31 & 96.80 \\
\ourrow \quad change $\boldsymbol\Delta^\star$ & 80.73 & 97.35 \\
\midrule
\multicolumn{3}{l}{\textit{(f) MoT, no state}} \\
\quad none & 73.04 & 93.95 \\
\ourrow \quad video (MoT-WAM) & 75.13 & 96.95 \\
\quad transition & 75.85 & 97.25 \\
\bottomrule
\end{fittable}
\end{table}

\paragraph{Patch alignment carries the viewpoint gain.}
Giving every patch the mean message (\emph{uniform weights}) or another patch's message (\emph{permuted patches}), or replacing the patch tokens with 392 unaligned learnable slots, the layout of compact-query designs~\cite{flare} (\emph{learnable queries}), yields 75.08\%, 75.10\%, and 77.12\% (Table~\ref{tab:ablation}c).
Under camera perturbations, RoT-WAM leads all three variants by 13.01--19.26 points, and the variants fall below MoT-WAM (Table~\ref{tab:supp-categories}).
Robot and language gains survive without alignment: uniform and permuted writes exceed RoT-WAM on robot initial state (49.81\% and 54.77\% vs.\ 45.42\%), and uniform weights and learnable queries keep most of the language gain (89.26\% and 89.33\% vs.\ 81.72\% for MoT-WAM).

\begin{figure}[t]
  \centering
  \includegraphics[width=0.94\textwidth,trim=27 24 45 10,clip]{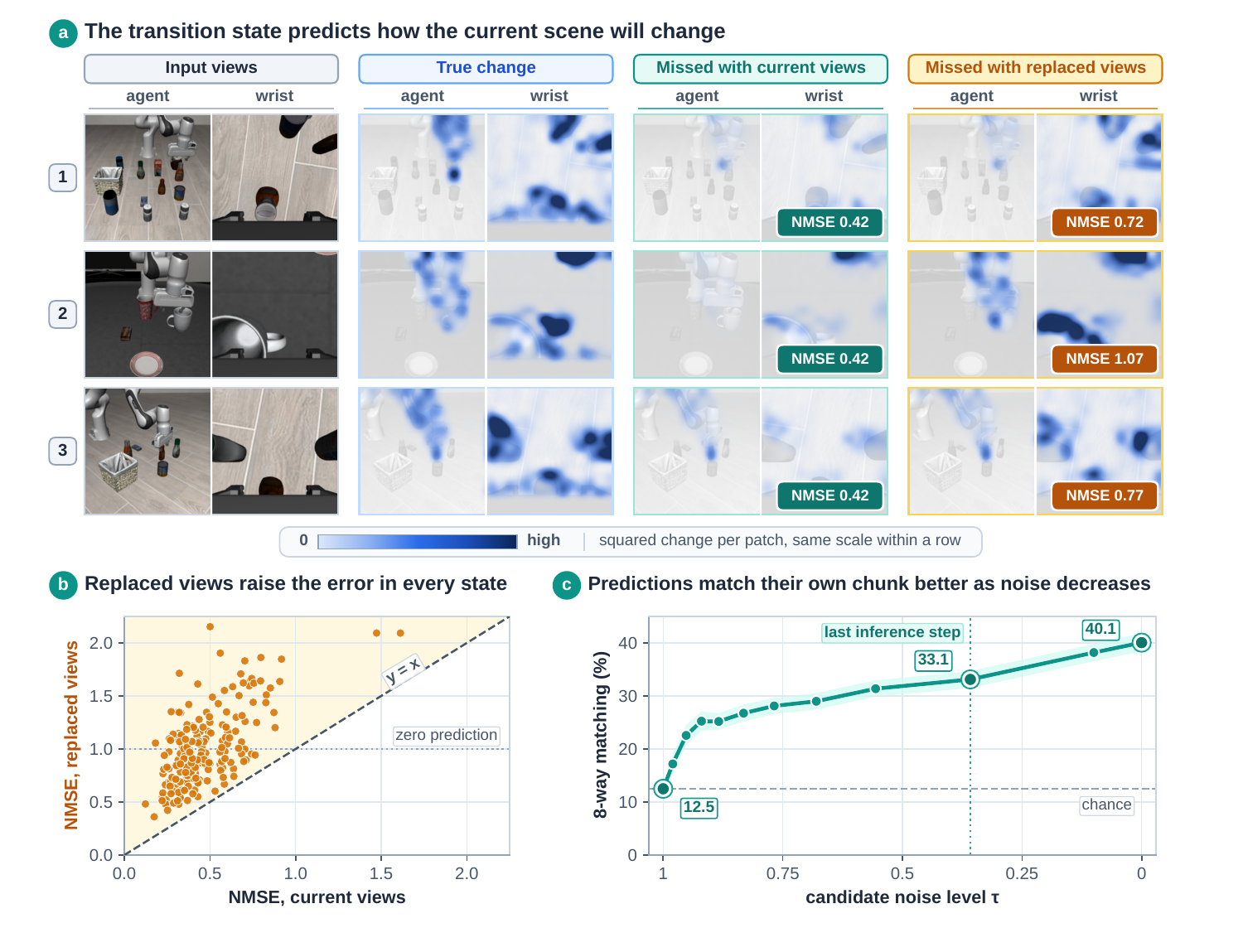}
  \caption{Counterfactual probe of the transition state (LingBot-Video-1.3B, 200 pre-contact LIBERO-Plus scenes; Sec.~\ref{sec:probe-experiments}). (a)~Three scenes near the median NMSE ($\tau\approx0.36$): true squared latent change per patch over one policy chunk, and squared error of the prediction from the current or replaced views (badges: NMSE over four policy chunks). (b)~Per-scene NMSE with current and replaced views (a matching-pose frame of another rollout; zero prediction: 1). (c)~Share of centered predictions closest in cosine to their own chunk vs.\ $\tau$ (95\% bootstrap band).}
  \label{fig:probe}
\end{figure}

\paragraph{Supervising change over appearance.}
Without $\mathcal L_{\mathrm{trans}}$, the read-back state gives 71.91\% with $\mathcal L_{\mathrm{act}}$ alone (\emph{none}) or 73.79\% with $\mathcal L_{\mathrm{vid}}$ (\emph{video}; Table~\ref{tab:ablation}d); adding $\mathcal L_{\mathrm{vid}}$ to $\mathcal L_{\mathrm{trans}}$ also lowers RoT-WAM to 74.71\%, likely because reconstructing full frames pulls shared features toward static appearance.
Predicting the endpoint latent $\Psi(o_e)$ instead of the change $\boldsymbol\Delta^\star$ similarly gives 75.31\% (Table~\ref{tab:ablation}e): as $\Psi(o_e)=\Psi(o_t)+\boldsymbol\Delta^\star$, the state must still reconstruct the observed $\Psi(o_t)$, which the relative target removes.
In stateless MoT (Table~\ref{tab:ablation}f), $\mathcal L_{\mathrm{vid}}$ raises success from 73.04\% to 75.13\% and $\mathcal L_{\mathrm{trans}}$ reaches only 75.85\%, 4.88 points below RoT-WAM under the same loss.

Reading and supervision act jointly; added capacity replaces neither: widening the state to $d_{\mathrm r}=512$ or $1024$, adding 79--330M parameters, lowers LIBERO-Plus to about 76\% (\supp{sec:supp-width}).

\subsection{What the transition state encodes}
\label{sec:probe-experiments}

We probe $\mathbf D_L$ to examine its content and why one step is effective (Fig.~\ref{fig:probe}; \supp{sec:supp-probe}).
From 200 pre-contact LIBERO-Plus scenes, we execute eight chunks each (four policy samples, four demonstrations), use them as candidates noised to the last inference level ($\tau\approx0.36$) unless noted, and score the decoded change by normalized mean squared error (NMSE; zero prediction: 1).
Before contact, chunk-specific change lies mostly on the robot: the robot mask dilated by one patch (the robot halo) covers 57\% of the agent-view patches but holds 98.4\% of its agent-view energy.

\begin{figure}[t]
  \centering
  \includegraphics[width=0.70\textwidth]{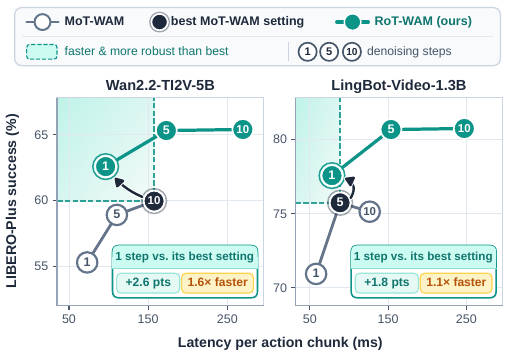}
  \caption{Accuracy versus latency. A single RoT-WAM step exceeds MoT-WAM at its best step count on LIBERO-Plus with 12--39\% lower latency, and reaches 95.50\% (LingBot) and 97.90\% (Wan2.2) on LIBERO (Table~\ref{tab:supp-latency}). Latency per 32-action chunk on one A800 (markers: steps).}
  \label{fig:latency}
\end{figure}

\paragraph{Grounded in the current views.}
The state reads the views by construction; the question is whether its accuracy comes from them, since pre-contact change is mostly robot motion that the instruction, proprioception, and chunk could already predict.
On policy chunks, the predicted change reaches an NMSE of 0.45.
Replacing both camera views with a rollout of the same case at a matching robot pose, while keeping instruction, proprioception, and chunks fixed, raises the error in all 200 scenes (NMSE 0.98), including on patches outside the robot halo ($0.78\to1.33$).
The prediction thus relies on the current views rather than on task or pose priors alone.
This view-grounded part is already present at the first denoising step, where every candidate is pure noise (NMSE 0.452 at $\tau=1$ vs.\ 0.451 at $\tau\approx0.36$; Fig.~\ref{fig:supp-probe-tau}), in line with step-1 caching and one-step inference.

\paragraph{Candidates add their motion direction.}
To isolate what varies with the candidate, we subtract the mean over the eight chunks from the predicted and true changes and match each prediction to the chunk closest in cosine similarity (Fig.~\ref{fig:probe}c).
At $\tau\approx0.36$, 8-way matching reaches 33.1\% (chance 12.5\%) and rises to 40.1\% for clean candidates (\supp{sec:supp-probe}).
On task objects outside the halo, which have not yet moved, matching stays near chance (17.0\%) and NMSE stays near 1 (Fig.~\ref{fig:supp-probe-tau}).
Before contact, the state thus pairs a view-grounded prediction, present from the first step, with the motion direction of each candidate, which lies mostly on the robot.

\subsection{Efficiency}
\label{sec:cost-experiments}

On the accuracy--latency plane (Fig.~\ref{fig:latency}), RoT-WAM with a single step lies above every MoT-WAM setting on LIBERO-Plus for both backbones, at 12--39\% lower latency than the best MoT-WAM setting.
On LIBERO, it trails ten-step RoT-WAM by 1.85 points with LingBot-Video-1.3B and by 0.20 with Wan2.2. At equal step counts, the per-layer write and read make a RoT-WAM call 1.3--2.0$\times$ as long for 4.93--7.28 points higher LIBERO-Plus success, and every setting fits the 500\,ms budget between planning calls (Table~\ref{tab:supp-latency}).
Since the view-grounded part of the state is formed at $\tau=1$ (Sec.~\ref{sec:probe-experiments}), caching $\mathbf D_\ell$ from step 1 lets the nine later steps skip the write, making each 9\% faster and a ten-step call 6.5\% faster (Table~\ref{tab:supp-cache}).
In training, dropping future-video tokens largely offsets the cost of RoT: on Wan2.2, RoT-WAM trains 3.4\% slower than MoT-WAM with 14--17\% less peak memory (\supp{sec:supp-latency}).

\section{Conclusion}
\label{sec:conclusion}

RoT-WAM replaces the policy-detached video prediction of MoT-based WAMs with a patch-aligned transition state that the action tokens write and read through their attention in every layer, supervised by the change of the backbone's own VAE latent.
The state forms at the first denoising step, and its parts act jointly: without the action-written state, patch alignment, attention bias, or change target, LIBERO-Plus falls to the MoT-WAM level or below.
One fixed design improves a matched MoT-WAM by 4.3--5.4 points across two backbones and two benchmarks, and a single step exceeds every tested MoT-WAM setting on LIBERO-Plus.

\paragraph{Limitations.}
All experiments are in simulation, and due to compute limits, each Wan2.2-TI2V-5B, RoboTwin~2.0, and ablation setting uses a single random seed.
Before contact, the predicted change lies mostly on the robot; deploying RoT-WAM on physical hardware during contact-rich manipulation will test whether the transition state also anticipates object-level motion.

\clearpage
{
    \small
    \bibliographystyle{icml2020_url}
    \bibliography{references}
}

%%%%%%%%% SUPPLEMENTARY MATERIAL / APPENDIX
\clearpage
\suppressfloats[t]
\appendix
\setcounter{section}{0}
\setcounter{table}{0}
\setcounter{figure}{0}
\setcounter{equation}{0}
\setcounter{algorithm}{0}
\renewcommand{\thesection}{\Alph{section}}
\renewcommand{\thetable}{S\arabic{table}}
\renewcommand{\thefigure}{S\arabic{figure}}
\renewcommand{\theequation}{S\arabic{equation}}
\renewcommand{\theHtable}{S\arabic{table}}
\renewcommand{\theHfigure}{S\arabic{figure}}
\renewcommand{\theHequation}{S\arabic{equation}}
\renewcommand{\thealgorithm}{S\arabic{algorithm}}
\providecommand{\theHalgorithm}{}\renewcommand{\theHalgorithm}{S\arabic{algorithm}}
\renewcommand{\theHsection}{S\Alph{section}}

\begin{center}
  \hrule height 2pt
  \vspace{0.15in}
  {\LARGE\bfseries RoT-WAM: Refinement of Transitions for World--Action Models \par}
  \vspace{0.08in}
  {\Large Supplementary Material \par}
  \vspace{0.12in}
  \hrule height 0.8pt
  \vspace{0.15in}
\end{center}

\begin{center}
\captionsetup{type=table,hypcap=false}
\captionof{table}{Backbone interfaces for the two-view LIBERO input of $224\times448$ pixels. $d_{\mathrm V}$ and $d_{\mathrm A}$ denote the hidden widths of the visual and action experts, $n_{\mathrm h}$ and $d_{\mathrm h}$ the number and dimension of the attention heads, and $L$ the number of Transformer layers. With $2\times2$ spatial patchification, the current observation comprises $N$ patches, and each patch target has dimension $d_\Delta=4\times(\text{latent channels})$.}
\label{tab:supp-dimensions}
\footnotesize
\begin{fittable}{\textwidth}{9}{lcccccccc}
\toprule
Backbone & $d_{\mathrm V}$ & $d_{\mathrm A}$ & $n_{\mathrm h}$ & $d_{\mathrm h}$ & $L$ & Latent channels & Patch grid ($N$) & $d_\Delta$ \\
\midrule
LingBot-Video-1.3B & 2048 & 1024 & 16 & 128 & 24 & 16 & $14\times28$ (392) & 64 \\
Wan2.2-TI2V-5B & 3072 & 1024 & 24 & 128 & 30 & 48 & $7\times14$ (98) & 192 \\
\bottomrule
\end{fittable}
\end{center}
\vspace{0.5em}

\section{Method details}
\label{sec:supp-method}

This section expands on Sec.~\ref{sec:method} of the main paper using the same notation.
Algorithm~\ref{alg:rot-layer} summarizes one denoising step of RoT-WAM.

\begin{algorithm}[!htb]
\caption{One denoising step of RoT-WAM. The visual expert computes $\{\mathbf K_\ell,\mathbf V_\ell,\mathbf E_\ell\}$ once per planning call, while only $\mathbf X$ and $\mathbf D$ propagate across layers. The dynamic relation $\mathcal R$ of Eq.~\eqref{eq:relation} is evaluated at $(\mathbf Z_\ell,\mathbf D_{\ell-1})$ in the write, at $(\mathbf Z_\ell,\mathbf D_\ell)$ in the read, and at $(\mathbf Z'_\ell,\mathbf D_\ell)$ in the terminal readout.}
\label{alg:rot-layer}
\small
\begin{algorithmic}[1]
\Require candidate $\mathbf A_\tau$, flow time $\tau$, cached $\{\mathbf K_\ell,\mathbf V_\ell,\mathbf E_\ell\}_{\ell=1}^{L}$
\State $\mathbf X_1\gets$ embedded $\mathbf A_\tau$;\quad $\mathbf D_0\gets\mathbf 0$
\For{$\ell=1,\dots,L$}
\State $\mathbf Z_\ell\gets\operatorname{Lin}\big(\operatorname{RMSNorm}(\mathbf X_\ell)\big)$ \Comment{action code}
\State $\mathbf D_\ell\gets\mathbf D_{\ell-1}+f^{\mathrm w}_\ell(\mathbf E_\ell,\mathbf D_{\ell-1},\mathbf P^{\mathrm w}\mathbf Z_\ell,\tau)$ \Comment{write}
\State $\mathbf Z'_\ell\gets\mathbf Z_\ell+f^{\mathrm r}_\ell(\mathbf Z_\ell,\mathbf P_{\mathrm{obs}}\mathbf D_\ell+\mathbf P_{\mathrm{act}}\mathbf Z_\ell)$ \Comment{read}
\State $\mathbf Y_\ell\gets\mathbf X_\ell+\mathbf g_\ell\odot(\mathbf O_\ell+\mathbf T_\ell)$ \Comment{readout}
\State $\mathbf X_{\ell+1}\gets$ remaining sublayers of layer $\ell$ on $\mathbf Y_\ell$
\EndFor
\State \Return $v_\theta$ from $\mathbf X_{L+1}$;\quad $\widehat{\boldsymbol\Delta}=\mathbf D_L\mathbf W_\Delta$ in training only
\end{algorithmic}
\end{algorithm}

\subsection{Interfaces and added parameters}
\label{sec:supp-dimensions}

Table~\ref{tab:supp-dimensions} lists the interface dimensions of the two video backbones.
The VAE compression ratio and $2\times2$ spatial patchification determine the dimension of the transition target.
Both backbones use $d_{\mathrm r}=256$ and $G=4$ relation groups of width $d_g=d_{\mathrm r}/G$.
Table~\ref{tab:supp-layer-params} breaks down the per-layer RoT parameters, and Tables~\ref{tab:supp-params} and~\ref{tab:supp-width} report the total parameter overhead for Wan2.2-TI2V-5B and LingBot-Video-1.3B.

\begin{table}[t]
\caption{RoT parameter breakdown per layer ($L$ layers in total) and for the shared transition head. All linear projections are bias-free.}
\label{tab:supp-layer-params}
\centering
\small
\renewcommand{\arraystretch}{1.12}\setlength{\tabcolsep}{10pt}\begin{tabular}{lr}
\toprule
Component & Parameters \\
\midrule
Two relation projections; four matrices in each of the write and read cells & $10\,d_{\mathrm r}^2$ \\
Evidence, action-code, up-, and flow-time projections & $d_{\mathrm r}(d_{\mathrm V}+3d_{\mathrm A})$ \\
Four RMSNorm scales of width $d_{\mathrm r}$ and the offset $\mathbf e_\ell$ & $5\,d_{\mathrm r}$ \\
RMSNorm scales on backbone features (evidence, action code) & $d_{\mathrm V}+d_{\mathrm A}$ \\
Per head: $\gamma^{\mathrm S}$, $G$ group logits, two head logits; per layer: $\gamma^{\mathrm V}$, $\beta$ & $n_{\mathrm h}(G+3)+2$ \\
\midrule
Transition head $\mathbf W_\Delta$ (once) & $d_{\mathrm r}d_\Delta$ \\
\bottomrule
\end{tabular}
\end{table}

\subsection{Dynamic relation and messages}
\label{sec:supp-relation}

While Sec.~\ref{sec:refinement} presents the single-head formulation for clarity, the multi-head implementation computes $\mathcal R$, the attention scores, and the softmax per head $h$ in each layer $\ell$:
\begin{equation}
\mathcal R_{\ell h}(\mathbf Z,\mathbf D)
=\gamma^{\mathrm S}_{\ell h}\sum_{g=1}^{G}\pi_{\ell hg}
\frac{\mathbf Z^{\mathrm q}_{\ell g}\,(\mathbf D^{\mathrm k}_{\ell g})^{\top}}{\sqrt{d_g}}.
\label{eq:supp-relation}
\end{equation}
Here $\mathbf Z^{\mathrm q}_{\ell g}$ and $\mathbf D^{\mathrm k}_{\ell g}$ denote the $g$th column groups of the projected states $\operatorname{RMSNorm}(\mathbf Z)\mathbf W^{\mathrm q}_\ell$ and $\operatorname{RMSNorm}(\mathbf D)\mathbf W^{\mathrm k}_\ell$, with $\mathbf W^{\mathrm q}_\ell,\mathbf W^{\mathrm k}_\ell\in\mathbb R^{d_{\mathrm r}\times d_{\mathrm r}}$ shared across heads.
Each head has softmax group weights $\pi_{\ell hg}$ and a learned $\tanh$ gate $\gamma^{\mathrm S}_{\ell h}$ initialized to zero.
Each layer evaluates Eq.~\eqref{eq:supp-relation} three times with shared parameters—in the write, the read, and the terminal readout—always using the latest $(\mathbf Z,\mathbf D)$ pair.
The base scores $\mathbf S^{\mathrm{base}}_{J,h}=\mathbf Q_{\mathrm A,h}\mathbf K_{J,h}^{\top}/\sqrt{d_{\mathrm h}}$ come from the backbone's action queries $\mathbf Q_{\mathrm A,h}$ and the observation, action, and (in LingBot) conditioning keys $\mathbf K_{J,h}$ of layer $\ell$, with the backbone's normalization and positional encoding.

Because $\mathbf D$ is defined on the observation patch grid, $\mathcal R$ biases only the action-to-patch scores.
In Eq.~\eqref{eq:relation}, the softmax runs over keys for each action position, so the bias also shifts weight between observation patches and action positions, whereas in Eq.~\eqref{eq:write} it runs over the $H$ action positions for each patch.
The heads of each message are pooled with learned convex weights $\omega^{\mathrm w}_{\ell h}$ and $\omega^{\mathrm r}_{\ell h}$; the read weights also pool the heads of the terminal readout:
\begin{equation}
\begin{aligned}
\mathbf M^{\mathrm w}_\ell&=\textstyle\sum_h\omega^{\mathrm w}_{\ell h}\,\mathbf P^{\mathrm w}_h\mathbf Z_\ell,\\
\mathbf M^{\mathrm r}_\ell&=\textstyle\sum_h\omega^{\mathrm r}_{\ell h}\big(\mathbf P_{\mathrm{obs},h}\mathbf D_\ell+\mathbf P_{\mathrm{act},h}\mathbf Z_\ell\big).
\end{aligned}
\label{eq:supp-messages}
\end{equation}

\begin{table}[!htb]
\caption{Parameters added by RoT to MoT-WAM on Wan2.2-TI2V-5B, including the transition head (millions); Table~\ref{tab:supp-width} reports those on LingBot-Video-1.3B. We train $d_{\mathrm r}=256$ on Wan2.2-TI2V-5B; the remaining columns list parameter counts for reference.}
\label{tab:supp-params}
\centering
\small
\renewcommand{\arraystretch}{1.12}\setlength{\tabcolsep}{10pt}\begin{tabular}{lccccc}
\toprule
$d_{\mathrm r}$ & 64 & 128 & 256 & 512 & 1024 \\
\midrule
Added (M) & 13.18 & 28.68 & 67.06 & 173.32 & 503.79 \\
\bottomrule
\end{tabular}
\end{table}

\subsection{States, update cells, and initialization}
\label{sec:supp-cells}

Both the visual evidence $\mathbf E_\ell$ and the action code $\mathbf Z_\ell$ are obtained by applying RMS normalization followed by a linear projection to the corresponding backbone features.
The write and read cells of Eqs.~\eqref{eq:write} and~\eqref{eq:read} consume the pooled messages of Eq.~\eqref{eq:supp-messages}:
\begin{equation}
\begin{aligned}
f^{\mathrm w}_\ell&=\alpha_\ell\operatorname{SiLU}\!\big(\operatorname{RMSNorm}^{\mathrm w}_\ell(\mathbf H^{\mathrm w})\big)\mathbf W^{\mathrm w}_{\mathrm o},\\
\mathbf H^{\mathrm w}&=\mathbf E_\ell\mathbf W^{\mathrm w}_{\mathrm E}+\mathbf D_{\ell-1}\mathbf W^{\mathrm w}_{\mathrm D}+\mathbf M^{\mathrm w}_\ell\mathbf W^{\mathrm w}_{\mathrm M}+\mathbf c_\ell,\\
f^{\mathrm r}_\ell&=\operatorname{SiLU}\!\big(\operatorname{RMSNorm}^{\mathrm r}_\ell(\mathbf H^{\mathrm r})\big)\mathbf W^{\mathrm r}_{\mathrm o},\\
\mathbf H^{\mathrm r}&=\mathbf Z_\ell\mathbf W^{\mathrm r}_{\mathrm Z}+\mathbf M^{\mathrm r}_\ell\mathbf W^{\mathrm r}_{\mathrm M}+\mathbf c_\ell,
\end{aligned}
\label{eq:supp-cells}
\end{equation}
with $\mathbf c_\ell=\boldsymbol\eta_\tau\mathbf W^{\mathrm c}_\ell+\mathbf e_\ell$ and $\alpha_\ell=\tfrac{2}{L}\operatorname{sigmoid}(\beta_\ell)$.
Here $\boldsymbol\eta_\tau\in\mathbb R^{d_{\mathrm A}}$ is the flow-time embedding of the action expert, through which $\tau$ enters Eq.~\eqref{eq:write}, and $\mathbf e_\ell$ is a learned vector broadcast across tokens.
The matrices $\mathbf W^{\mathrm w}_{\cdot},\mathbf W^{\mathrm r}_{\cdot}$ are bias-free, of shape $d_{\mathrm r}\times d_{\mathrm r}$, and layer-specific; the implementation parameterizes $\mathbf W^{\mathrm r}_{\mathrm Z}$ as the sum of two such matrices, both included in Table~\ref{tab:supp-layer-params}.

Each RoT layer contains six RMS normalizations ($\epsilon=10^{-6}$, learned scale initialized to one, no bias).
Initialization sets $\gamma^{\mathrm S}_{\ell h}=\gamma^{\mathrm V}_\ell=0$ and $\alpha_\ell=1/L$, so each RoT layer reduces to the exact backbone layer at the start of training; zero-initialized logits yield uniform group and head weights, $\mathbf e_\ell\sim\mathcal N(0,0.02^2)$, and all remaining projections use standard linear initialization.
Training runs in BF16 mixed precision, keeping softmaxes, gates, and head/group mixing weights in FP32.

\subsection{Attention masks and the terminal readout}
\label{sec:supp-masks}

Table~\ref{tab:supp-visibility} summarizes the attention connectivity.
Future-video tokens are present only in training configurations that include the video-generation loss.
In the write, the read, and the terminal readout, all action positions remain unmasked, including padded positions; action-padding masks are applied only in the training losses and endpoint frame selection.

\begin{table}[t]
\caption{Attention connectivity of observation (C), future-video (F), conditioning (T: text tokens and one proprioception token), and action (A) tokens. Wan uses separate cross-attention for conditioning, whereas LingBot includes valid conditioning keys in its joint attention stream.}
\label{tab:supp-visibility}
\centering
\footnotesize
\renewcommand{\arraystretch}{1.12}\setlength{\tabcolsep}{10pt}
\begin{tabular}{llcccc}
\toprule
Backbone & Query & C & F & T & A \\
\midrule
Wan & observation & \checkmark & $\times$ & cross-attn. & $\times$ \\
 & future video & \checkmark & \checkmark & cross-attn. & $\times$ \\
 & action & \checkmark & $\times$ & cross-attn. & \checkmark \\
\midrule
LingBot & observation & \checkmark & $\times$ & valid keys & $\times$ \\
 & future video & \checkmark & \checkmark & valid keys & $\times$ \\
 & conditioning & \checkmark & $\times$ & valid keys & $\times$ \\
 & action & \checkmark & $\times$ & valid keys & \checkmark \\
\bottomrule
\end{tabular}
\end{table}

The terminal readout (Eq.~\eqref{eq:terminal}) executes the layer-$\ell$ backbone attention with the biased action-to-patch scores while retaining the backbone's remaining scores, values, positional encodings, and masks.
In LingBot, the action queries also attend to the conditioning keys, so for head $h$
\begin{equation}
\begin{aligned}
\mathbf O_\ell&=\operatorname{RMSNorm}_{\mathrm{post}}\Big(\mathcal O_{\mathrm A}\big(\operatorname{Concat}_h\big[\widetilde{\mathbf P}_h\mathbf V_h\big]\big)\Big),\\
\widetilde{\mathbf P}_h&=\operatorname{softmax}\big[\mathbf S_{\mathrm{obs},h}(\mathbf Z'_\ell,\mathbf D_\ell)\,\big|\,\mathbf S^{\mathrm{base}}_{\mathrm{cond},h}\,\big|\,\mathbf S_{\mathrm{act},h}\big],
\end{aligned}
\label{eq:supp-terminal}
\end{equation}
where padded conditioning keys are masked, $\mathbf V_h$ stacks the corresponding values, and $\mathcal O_{\mathrm A}$ and $\operatorname{RMSNorm}_{\mathrm{post}}$ denote the backbone's output projection and post-attention normalization.
The pooled state readout $\mathbf T_\ell$ is added after both operations, weighted by the joint softmax over observation and action keys.
At inference, the visual expert caches $\{\mathbf K_\ell,\mathbf V_\ell,\mathbf E_\ell\}$ once per planning call (including conditioning keys and values in LingBot); $\mathbf Z$ and $\mathbf D$ are recomputed at every denoising step, except in \emph{candidate, step 1} (cached write; Sec.~\ref{sec:supp-protocol}), which reuses $\mathbf D_\ell$ from the first step.

\subsection{Training objectives}
\label{sec:supp-objectives}

\paragraph{Action loss.}
The action loss weights the masked velocity error by a function of the flow time:
\begin{equation}
\mathcal L_{\mathrm{act}}=\mathbb E\Big[\,w(\tau)\,\operatorname{MSE}_{\mathrm{valid}}\big(v_\theta(\mathbf A_\tau,\tau\mid\mathcal C_t),\,\mathbf v^\star\big)\Big],
\label{eq:supp-action-loss}
\end{equation}
where $\operatorname{MSE}_{\mathrm{valid}}$ averages over all action dimensions across non-padded chunk positions.
The flow time is sampled as $\tau=\phi_{s}(\xi)$ with $\xi\sim\mathcal U(0,1)$, $\phi_s(x)=sx/(1+(s-1)x)$, and shift $s=5$.
The weighting function is $w(\tau)=\big(y(\tau)-y_{\min}\big)/c$ with $y(\tau)=\exp[-2(\tau-\tfrac12)^2]$, where $y_{\min}$ is the minimum of $y$ and $c$ is the mean of $y-y_{\min}$ over the 1,000-point training grid $\tau_j=\phi_s(1-j/N_{\mathrm{time}})$, $j=0,\dots,N_{\mathrm{time}}-1$.
At inference, the Euler solver integrates across ten noise levels (1.000, 0.980, 0.952, 0.920, 0.884, 0.832, 0.768, 0.680, 0.556, and 0.358), except in the step-count evaluation of Sec.~\ref{sec:cost-experiments}.

\paragraph{Video loss.}
When enabled (MoT-WAM), $\mathcal L_{\mathrm{vid}}$ trains the visual expert via flow matching on future-video latents at an independently sampled video flow time (shift $s=1$ for LingBot, $s=5$ for Wan); the clean current-frame latent is conditioned on and excluded from the loss.

\begin{figure}[t]
  \centering
  \includegraphics[width=0.68\textwidth]{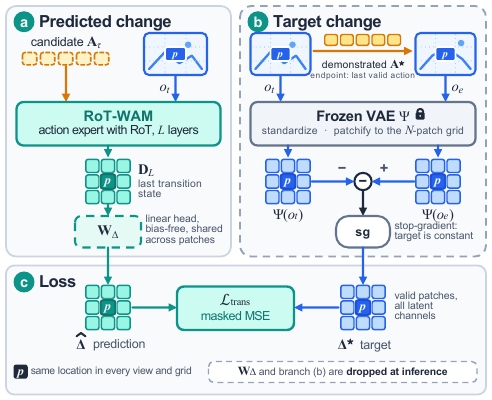}
  \caption{Latent-change supervision in place of video generation (Sec.~\ref{sec:supervision}). (a)~A linear head $\mathbf W_\Delta$ maps the final transition state $\mathbf D_L$ to the predicted change $\widehat{\boldsymbol\Delta}$. (b)~The target $\boldsymbol\Delta^\star$ is the displacement of the backbone's frozen VAE latent $\Psi$ from $o_t$ to the chunk endpoint $o_e$, canceling static appearance. (c)~$\mathcal L_{\mathrm{trans}}$ regresses the per-patch displacement; $\mathbf W_\Delta$ and the target branch are discarded at inference.}
  \label{fig:loss}
\end{figure}

\paragraph{Transition target.}
Fig.~\ref{fig:loss} illustrates the latent-change target and loss.
Each LIBERO training window spans 33 observation frames and 32 actions.
The endpoint $o_e$ is the observation immediately following the last valid action of the chunk (matched within a timestamp tolerance of $10^{-4}$\,s); chunks lacking a valid endpoint across all views are excluded from $\mathcal L_{\mathrm{trans}}$ while still contributing to $\mathcal L_{\mathrm{act}}$.
The target thus spans the full $H$-action horizon predicted by each denoising pass, whereas closed-loop execution runs the first ten actions as in FastWAM~\cite{fastwam} (Sec.~\ref{sec:supp-protocol}).
Both $o_t$ and $o_e$ undergo the same clip-level preprocessing (two $224\times224$ views composed into $224\times448$) and are encoded independently as single frames without gradient using the VAE posterior mean.
Each latent is standardized with the backbone's channel statistics and patchified into $2\times2$ spatial blocks, yielding $\boldsymbol\Delta^\star\in\mathbb R^{N\times d_\Delta}$.
$\mathcal L_{\mathrm{trans}}$ averages the squared error over all patches and channels of valid chunks without flow-time weighting.
Because $\boldsymbol\Delta^\star$ is fixed by the demonstrated trajectory, it remains identical across noise draws and flow times $\tau$.
\section{Experimental protocol}
\label{sec:supp-protocol}

\paragraph{Benchmarks.}
LIBERO~\cite{libero} comprises four suites of ten tasks each (Spatial, Object, Goal, and Long); we evaluate 50 rollouts per task and report the mean success rate across the four suites.
LIBERO-Plus~\cite{liberoplus} perturbs the same tasks along seven axes; its 10,030 test cases span 1,599 Camera, 1,550 Robot, 1,537 Language, 1,142 Light, 1,076 Background, 1,601 Noise, and 1,525 Layout instances, and we report the pooled success rate within each category and across all 10,030 episodes.
RoboTwin~2.0~\cite{robotwin2} comprises 50 bimanual manipulation tasks on the ALOHA-AgileX embodiment; under its clean protocol, a single multi-task policy trained on clean demonstrations is evaluated for 100 trials per task in randomized scenes (C2R, varying clutter, lighting, background, and table height) and clean scenes (C2C), with Avg.\ denoting their mean.

\begin{table}[!htb]
\caption{Training image transforms. Ranges denote uniform draws; brightness, contrast, and saturation are multiplicative factors, gamma an exponent, hue a circular shift, and exposure a shift in stops. Mix gives the shares of photometric-only, noise-only, and combined transforms.}
\label{tab:supp-transform}
\centering
\small
\renewcommand{\arraystretch}{1.10}\setlength{\tabcolsep}{12pt}\begin{tabular}{lcc}
\toprule
 & LIBERO & RoboTwin \\
\midrule
Transform probability & 0.65 & 0.5 \\
Mix & 1/4, 1/4, 1/2 & 1/3, 1/3, 1/3 \\
Brightness, contrast & $[0.7,1.3]$ & $[0.8,1.2]$ \\
Saturation & $[0.75,1.25]$ & $[0.8,1.2]$ \\
Hue shift & $\pm0.04$ & $\pm0.03$ \\
Gamma & $[0.8,1.25]$ & $[0.9,1.1]$ \\
Exposure (stops) & $\pm0.25$ & -- \\
Noise std.\ & 0.015 & 0.01 \\
Crop side ratio & $[0.92,1]$ & $[0.95,1]$ \\
Rotation & $\pm8^\circ$ & $\pm5^\circ$ \\
\bottomrule
\end{tabular}
\end{table}

\begin{table}[t]
\caption{Summary of local model configurations (LingBot: LingBot-Video-1.3B; Wan2.2: Wan2.2-TI2V-5B). $\checkmark$/$\times$ indicates whether the loss term (weight 1/0) or training image transform (Aug.) is active.}
\label{tab:supp-configurations}
\centering
\footnotesize
\begin{fittable}{\textwidth}{7}{lllcccc}
\toprule
Reported in & Backbone & Model and variant & $d_{\mathrm r}$ & $\mathcal L_{\mathrm{trans}}$ & $\mathcal L_{\mathrm{vid}}$ & Aug. \\
\midrule
\multicolumn{7}{@{}l}{\textit{LIBERO and LIBERO-Plus}} \\
Tables \ref{tab:liberoplus-main}, \ref{tab:ablation}, \ref{tab:supp-categories}, \ref{tab:supp-suites}, \ref{tab:supp-latency}; Fig.~\ref{fig:latency} & LingBot & MoT-WAM & -- & $\times$ & $\checkmark$ & $\checkmark$ \\
Tables \ref{tab:liberoplus-main}, \ref{tab:ablation}, \ref{tab:supp-categories}, \ref{tab:supp-suites}, \ref{tab:supp-width}, \ref{tab:supp-latency}; Figs.~\ref{fig:probe}, \ref{fig:latency} & LingBot & RoT-WAM (\emph{candidate, all steps}) & 256 & $\checkmark$ & $\times$ & $\checkmark$ \\
Tables \ref{tab:ablation}, \ref{tab:supp-categories}, \ref{tab:supp-cache} & LingBot & RoT-WAM, cached step-1 write (\emph{candidate, step 1}) & 256 & $\checkmark$ & $\times$ & $\checkmark$ \\
Table~\ref{tab:ablation} & LingBot & MoT, no additional loss (\emph{none}) & -- & $\times$ & $\times$ & $\checkmark$ \\
Table~\ref{tab:ablation} & LingBot & MoT, transition loss (\emph{transition}) & -- & $\checkmark$ & $\times$ & $\checkmark$ \\
Table~\ref{tab:ablation} & LingBot & RoT, no read or readout (\emph{not read}) & 256 & $\checkmark$ & $\times$ & $\checkmark$ \\
Table~\ref{tab:ablation} & LingBot & RoT, no additional loss (\emph{none}) & 256 & $\times$ & $\times$ & $\checkmark$ \\
Table~\ref{tab:ablation} & LingBot & RoT, video loss only (\emph{video}) & 256 & $\times$ & $\checkmark$ & $\checkmark$ \\
Table~\ref{tab:ablation} & LingBot & RoT, both losses (\emph{transition + video}) & 256 & $\checkmark$ & $\checkmark$ & $\checkmark$ \\
Table~\ref{tab:ablation} & LingBot & RoT, constant write (\emph{observation only}) & 256 & $\checkmark$ & $\times$ & $\checkmark$ \\
Tables \ref{tab:ablation}, \ref{tab:supp-categories} & LingBot & RoT, pure-noise write (\emph{pure-noise actions}) & 256 & $\checkmark$ & $\times$ & $\checkmark$ \\
Tables \ref{tab:ablation}, \ref{tab:supp-categories} & LingBot & RoT, uniform write (\emph{uniform weights}) & 256 & $\checkmark$ & $\times$ & $\checkmark$ \\
Tables \ref{tab:ablation}, \ref{tab:supp-categories} & LingBot & RoT, permuted write (\emph{permuted patches}) & 256 & $\checkmark$ & $\times$ & $\checkmark$ \\
Tables \ref{tab:ablation}, \ref{tab:supp-categories} & LingBot & RoT, unaligned slots (\emph{learnable queries}) & 256 & $\checkmark$ & $\times$ & $\checkmark$ \\
Table~\ref{tab:ablation} & LingBot & RoT, no attention bias ($\mathcal R=0$) & 256 & $\checkmark$ & $\times$ & $\checkmark$ \\
Table~\ref{tab:ablation} & LingBot & RoT, endpoint target $\Psi(o_e)$ & 256 & $\checkmark$ & $\times$ & $\checkmark$ \\
Table~\ref{tab:supp-width} & LingBot & RoT, width study & 64, 128, 512, 1024 & $\checkmark$ & $\times$ & $\checkmark$ \\
Table~\ref{tab:supp-width} & LingBot & RoT, width study (no image transforms) & 64 & $\checkmark$ & $\times$ & $\times$ \\
Tables \ref{tab:backbone-transfer}, \ref{tab:supp-latency}; Fig.~\ref{fig:latency} & Wan2.2 & MoT-WAM (FastWAM trained by us) & -- & $\times$ & $\checkmark$ & $\checkmark$ \\
Tables \ref{tab:backbone-transfer}, \ref{tab:supp-latency}; Fig.~\ref{fig:latency} & Wan2.2 & RoT-WAM & 256 & $\checkmark$ & $\times$ & $\checkmark$ \\
\midrule
\multicolumn{7}{@{}l}{\textit{RoboTwin 2.0}} \\
Table~\ref{tab:robotwin-main} & LingBot & MoT-WAM & -- & $\times$ & $\checkmark$ & $\checkmark$ \\
Table~\ref{tab:robotwin-main} & LingBot & RoT-WAM & 256 & $\checkmark$ & $\times$ & $\checkmark$ \\
\bottomrule
\end{fittable}
\end{table}

\paragraph{Training.}
On LIBERO, we follow the training dataset of FastWAM~\cite{fastwam}: a single multi-suite policy is trained jointly across all four suites (1,712 demonstrations, 277,713 timesteps after filtering no-op steps) for 21,700 updates (ten epochs) using AdamW (learning rate $10^{-4}$, $(\beta_1,\beta_2)=(0.9,0.95)$, weight decay 0.01), 5\% linear warmup, cosine decay, and a global batch size of 128 across eight GPUs.
On RoboTwin~2.0, one multi-task policy is trained on the 2,500 clean demonstrations (50 per task, with 1\% held out for validation) for ten epochs across 64 GPUs (batch size 1,024) under the same optimizer schedule; the head view ($256\times320$) and two wrist views ($128\times160$ each, tiled below it) form a single $384\times320$ composite image, with 14-dimensional proprioceptive states and actions.
Training updates the visual and action experts, the RoT modules, and the proprioceptive encoder while keeping the VAE and text encoder frozen.
The action expert is initialized by linearly interpolating the corresponding weights of the visual expert (rescaling last-dimension changes by $\sqrt{d_{\mathrm{src}}/d_{\mathrm{tgt}}}$), with its action input projection and output head initialized randomly.
All trained models, MoT-WAM included, apply the clip-level image transforms of the public ImageWAM codebase (Table~\ref{tab:supp-transform}).

\paragraph{Evaluation.}
LIBERO and LIBERO-Plus provide agent-view and wrist-camera images alongside an eight-dimensional proprioceptive state; both views are rotated by $180^\circ$, resized to $224\times224$, concatenated horizontally, and scaled to $[-1,1]$.
Each seven-dimensional action comprises a six-dimensional end-effector delta pose and a gripper command, normalized to $[-1,1]$ using the training extrema; the simulator employs an OSC-Pose controller with delta bounds of $\pm0.05$ (translation) and $\pm0.5$ (axis-angle rotation).
Each planning call denoises a 32-action chunk in ten Euler steps and executes the first ten actions open-loop at 20\,Hz without temporal ensembling.
Following FastWAM~\cite{fastwam}, episodes allow 400 policy steps after 30 settling steps (700 for LIBERO-Long), and all models are evaluated at their final checkpoint with evaluation seed 42.
The matched LingBot-Video-1.3B baselines and RoT-WAM models are trained across three shared random seeds under identical configurations; we report the mean\,$\pm$\,std over the three runs, weighting LIBERO-Plus aggregates by episode count. All remaining experiments use a single training run, with ablations, the width study, the counterfactual probe, and latency benchmarks evaluated on the first matched seed.
Paired LIBERO-Plus comparisons are evaluated across the 10,030 episodes of the first matched seed, clustered by the 40 underlying tasks via a Wilcoxon signed-rank test on per-task differences and a 20,000-draw task-level bootstrap confidence interval (Table~\ref{tab:supp-tests}). Because task-level resampling captures variation across tasks for fixed weights rather than across training seeds, single-run differences within the three-seed range of Sec.~\ref{sec:exp-setup} are treated as ties.
RoboTwin~2.0 comparisons use paired sign tests across the 50 tasks with Holm step-down correction across the C2C and C2R settings.

\begin{table}[t]
\caption{Paired task-level tests on LIBERO-Plus (first matched seed, 10,030 cases). $\Delta$: aggregate success-rate difference (points); $p$ and Interval: two-sided Wilcoxon signed-rank $p$-value and 95\% bootstrap confidence interval over the 40 tasks.}
\label{tab:supp-tests}
\centering
\footnotesize
\renewcommand{\arraystretch}{1.10}\setlength{\tabcolsep}{12pt}\begin{tabular}{lrrr}
\toprule
Comparison & $\Delta$ & $p$ & Interval \\
\midrule
\multicolumn{4}{@{}l}{\textit{RoT-WAM vs.}} \\
    \quad MoT-WAM & $+5.60$ & 0.006 & $[2.0,9.7]$ \\
    \quad observation only & $+5.82$ & $1\times10^{-4}$ & $[3.3,8.5]$ \\
    \quad uniform weights & $+5.65$ & $7\times10^{-5}$ & $[3.1,8.4]$ \\
    \quad permuted patches & $+5.63$ & 0.013 & $[1.8,10.4]$ \\
    \quad learnable queries & $+3.61$ & 0.002 & $[1.5,5.8]$ \\
    \quad endpoint target & $+5.42$ & $6\times10^{-4}$ & $[2.9,8.0]$ \\
    \quad not read (no read/readout) & $+4.26$ & 0.10 & $[0.8,8.2]$ \\
    \quad pure-noise actions & $+1.15$ & 0.41 & $[-0.7,2.9]$ \\
\midrule
\multicolumn{4}{@{}l}{\textit{vs.\ MoT-WAM}} \\
    \quad not read (no read/readout) & $+1.34$ & 0.10 & $[-1.9,4.6]$ \\
    \quad uniform weights & $-0.05$ & 0.29 & $[-3.9,4.5]$ \\
    \quad permuted patches & $-0.03$ & 0.61 & $[-4.5,4.3]$ \\
    \quad learnable queries & $+1.99$ & 0.71 & $[-1.3,6.1]$ \\
    \quad pure-noise actions & $+4.45$ & 0.010 & $[1.4,7.8]$ \\
\midrule
\multicolumn{4}{@{}l}{\textit{Pure-noise actions vs.}} \\
    \quad observation only & $+4.67$ & $3\times10^{-4}$ & $[2.6,6.9]$ \\
\bottomrule
\end{tabular}
\end{table}

\paragraph{Model selection.}
Under the default training protocol on the first LingBot-Video-1.3B seed (Sec.~\ref{sec:supp-width}), $d_{\mathrm r}=256$ achieves the highest in-distribution LIBERO success (97.35\%); we fix $d_{\mathrm r}=256$ and the RoT architecture without re-tuning for the remaining seeds, Wan2.2-TI2V-5B, and RoboTwin~2.0.

\paragraph{Writer of the state.}
In \emph{observation only} (constant write; Table~\ref{tab:ablation}b), we replace the action code $\mathbf Z_\ell$ in the write step (including its query in $\mathcal R$) with a constant vector whose entries are $1/\sqrt{d_{\mathrm r}}$; the backbone scores, the read step, and the terminal readout remain unchanged, with $\mathcal R$ still queried by the action codes, so every patch receives an identical action message regardless of the action tokens.
In \emph{pure-noise actions} (pure-noise write; Table~\ref{tab:ablation}b), the action expert executes two parallel passes sharing the observation, proprioceptive state, and instruction.
The pure-noise pass takes freshly sampled Gaussian noise as its action input at $\tau=1$ and runs the full RoT layer to produce states $\mathbf D'_\ell$; the main pass takes the candidate $\mathbf A_\tau$, bypasses its own write step, sets $\mathbf D_\ell=\mathbf D'_\ell$, and executes the read, $\mathcal R$, and terminal readout as usual.
The action loss is evaluated on the main pass and the transition loss on $\mathbf D'_L$ against $\boldsymbol\Delta^\star$, with gradients propagating through both passes; at inference, fresh noise is drawn at each denoising step.
In \emph{candidate, step 1} (cached write; Table~\ref{tab:ablation}b), only inference changes relative to the first matched RoT-WAM model: at the initial denoising step ($\tau=1$), all 24 RoT layers run unchanged and cache $\mathbf D_\ell$ after each write step; across the nine subsequent steps, each layer skips Eq.~\eqref{eq:write} and executes the read and terminal readout using the cached $\mathbf D_\ell$ and the current step's action code $\mathbf Z_\ell$.

\begin{table}[!htb]
\caption{LIBERO-Plus success rates (\%) per perturbation category for the ablation variants of Table~\ref{tab:ablation} (first matched seed): \emph{pure-noise actions}, the three patch-alignment ablations (\emph{uniform weights}, \emph{permuted patches}, and \emph{learnable queries}), and RoT-WAM with step-1 caching (\emph{candidate, step 1}; Sec.~\ref{sec:supp-latency}). Categories follow Table~\ref{tab:liberoplus-main}; Agg.\ pools all 10,030 cases; shaded: RoT-WAM.}
\label{tab:supp-categories}
\centering
\scriptsize
\begin{fittable}{\columnwidth}{8}{lrrrrrr>{\columncolor{tabRun}}r}
\toprule
 & & & \multicolumn{3}{c}{alignment ablated} & & \\
\cmidrule(lr){4-6}
Category & MoT-WAM & pure-noise & uniform & permuted & queries & step 1 & RoT-WAM \\
\midrule
Camera & 77.67 & 77.74 & 66.67 & 72.55 & 72.92 & 85.18 & 85.93 \\
Robot & 37.61 & 54.77 & 49.81 & 54.77 & 42.77 & 44.58 & 45.42 \\
Language & 81.72 & 88.48 & 89.26 & 83.67 & 89.33 & 91.48 & 90.76 \\
Light & 90.28 & 92.47 & 94.75 & 88.18 & 93.61 & 94.57 & 95.10 \\
Background & 70.72 & 73.88 & 60.69 & 61.15 & 71.28 & 73.79 & 74.54 \\
Noise & 91.19 & 92.25 & 88.76 & 88.76 & 92.00 & 95.69 & 95.63 \\
Layout & 78.89 & 78.82 & 76.39 & 75.54 & 80.26 & 79.54 & 79.02 \\
\midrule
Agg. & 75.13 & 79.58 & 75.08 & 75.10 & 77.12 & 80.54 & 80.73 \\
\bottomrule
\end{fittable}
\end{table}

\paragraph{Patch-alignment and bias variants.}
Three variants in Table~\ref{tab:ablation}c ablate the patch-aligned write while holding all other components of RoT-WAM fixed (the candidate $\mathbf A_\tau$, 392 state tokens of width $d_{\mathrm r}=256$, the patch-ordered target $\boldsymbol\Delta^\star$, the training losses, and the evaluation protocol).
RoT-WAM outperforms all three most pronouncedly under camera perturbations, by 13.01--19.26 points (Table~\ref{tab:supp-categories}); under robot-initial-state perturbations, the uniform and permuted writes, like \emph{pure-noise actions}, score above RoT-WAM (49.81\%, 54.77\%, and 54.77\% vs.\ 45.42\%), with all variants exceeding MoT-WAM (37.61\%).
\emph{Uniform weights} (uniform write in Table~\ref{tab:ablation}c) replaces $\mathbf P^{\mathrm w}$ in Eq.~\eqref{eq:write} with uniform weights across valid action positions.
\emph{Permuted patches} (permuted write) randomly permutes the rows of $\mathbf P^{\mathrm w}$ within each camera view, drawing a fresh permutation shared across layers on each forward pass.
\emph{Learnable queries} replaces the patch-aligned tokens with learnable slots that aggregate visual evidence by cross-attention.
Slot $s$ has a query vector $\mathbf q_s$ (a learned projection of a sinusoidal positional encoding of $s$) and in each layer aggregates $\mathbf E^{\mathrm S}_s=\sum_c A_{sc}\mathbf E_c$, where $A_{sc}=\operatorname{softmax}_c(H_{sc})$, $H_{sc}=\mathbf q_s^{\top}\mathbf k_c/\sqrt{d_{\mathrm r}}$, and $\mathbf k_c$ is a learned projection of $\operatorname{RMSNorm}(\mathbf E_c)$.
The base scores enter as $\mathbf S^{\mathrm{base}}_{\mathrm{obs}}\mathbf A^{\top}$, and the write, read, and terminal readout operate on the slots in the same manner as on the patch tokens.
For supervision, the same attention logits, normalized across slots, project the final slot state back to the patch grid: $\hat{\boldsymbol\Delta}_c=\mathbf W_\Delta\sum_s B_{cs}\mathbf D^{\mathrm S}_s$ with $B_{cs}=\operatorname{softmax}_s(H_{sc})$.
The slots must therefore learn the spatial correspondence to patches that RoT enforces by construction.
Finally, the \emph{read, no bias} variant ($\mathcal R=0$ in Table~\ref{tab:ablation}a) retains the patch-aligned state and action attention but zeroes $\mathcal R$, so the write, read, and terminal readout route solely via the static appearance scores $\mathbf S^{\mathrm{base}}_{\mathrm{obs}}$.

\paragraph{Baselines and table conventions.}
Table~\ref{tab:supp-configurations} summarizes the configuration of every locally trained model; in loss ablations, the video prediction head is frozen whenever $\mathcal L_{\mathrm{vid}}$ is omitted, and in the MoT \emph{transition} variant (Table~\ref{tab:ablation}f), $\mathcal L_{\mathrm{trans}}$ supervises the visual expert in place of $\mathcal L_{\mathrm{vid}}$ with no transition state.
External benchmark numbers, including aggregate scores, are taken as reported in prior work and benchmark evaluations~\cite{liberoplus,wamrobustness,robotwinleaderboard}.
P.T.\ denotes method-specific large-scale robot-policy pretraining (excluding standard initialization from pretrained vision or video backbones).
Param.\ sums the parameters of the visual encoder (VLM or DINO), video backbone, and action expert, excluding frozen text encoders such as T5; for Qwen-RobotManip~\cite{qwenrobotmanip}, whose exact parameter count is unreported, we list an estimate from its component models.
For Faster-WAM (Ma \etal)~\cite{fasterwamdot}, we report the three-run mean of its latest revision and map its Object and Sensor categories to Layout and Noise, under which its reported FastWAM baseline matches ours entry by entry.
All success rates are rounded to two decimal places, and reported $\Delta$ values are computed from the rounded rates.
\section{Additional results}
\label{sec:supp-results}

\subsection{Per-suite results}
\label{sec:supp-suites}

Table~\ref{tab:supp-suites} breaks down the matched comparison of Sec.~\ref{sec:main-results} across the four task suites.
On LIBERO-Plus, the three training seeds achieve 75.13\%, 75.78\%, and 75.68\% for MoT-WAM and 80.73\%, 81.08\%, and 79.87\% for RoT-WAM.

\begin{table}[t]
  \centering
  \caption{Matched LingBot-Video-1.3B models per task suite (success rates, \%, mean\,$\pm$\,std over three training runs). Overall is weighted by episode count on LIBERO-Plus and is the unweighted mean across the four suites on LIBERO.}
  \label{tab:supp-suites}
  \footnotesize
  \setlength{\tabcolsep}{8pt}
  \renewcommand{\arraystretch}{1.18}% the rotated group labels fit their three rows
  \begin{tabular}{llrrrrr}
    \toprule
     & Model & Spatial & Object & Goal & Long & Overall \\
    \midrule
    \multirow{3}{*}{\rotatebox{90}{\scriptsize LIBERO}} & MoT-WAM & 97.87\sd{0.61} & 99.07\sd{1.29} & 97.27\sd{0.58} & 92.53\sd{0.31} & 96.68\sd{0.38} \\
     & RoT-WAM & 97.53\sd{0.92} & 99.33\sd{0.31} & 97.93\sd{0.42} & 94.73\sd{0.70} & 97.38\sd{0.30} \\
     & $\Delta$ & $-0.34$ & $+0.26$ & $+0.66$ & $+2.20$ & $+0.70$ \\
    \midrule
    \multirow{3}{*}{\rotatebox{90}{\scriptsize L.-Plus}} & MoT-WAM & 80.20\sd{2.98} & 79.94\sd{2.37} & 72.10\sd{0.58} & 70.20\sd{1.88} & 75.53\sd{0.35} \\
     & RoT-WAM & 84.54\sd{2.02} & 84.54\sd{1.87} & 77.77\sd{2.14} & 75.66\sd{0.49} & 80.56\sd{0.62} \\
     & $\Delta$ & $+4.34$ & $+4.60$ & $+5.67$ & $+5.46$ & $+5.03$ \\
    \bottomrule
  \end{tabular}
\end{table}

\subsection{State width}
\label{sec:supp-width}

Table~\ref{tab:supp-width} varies the transition-state width $d_{\mathrm r}$ while keeping the widths of both backbone experts fixed.
On LIBERO-Plus, $d_{\mathrm r}=128$ and $256$ outperform MoT-WAM (75.13\%) by 3.64 and 5.60 points, whereas $d_{\mathrm r}=64$, $512$, and $1024$ remain within 1.2 points of the baseline; in-distribution LIBERO stays between 96.10\% and 97.35\%.
Under the default training protocol, both benchmarks peak at $d_{\mathrm r}=256$: widening the state to 512 or 1024 expands the added modules to 126.0M and 377.8M parameters, which maintain LIBERO at 96.10--97.00\% but score 4.42--4.55 points lower on LIBERO-Plus, confirming that the robustness gain does not stem from extra parameter capacity.
For reference, training $d_{\mathrm r}=64$ without image transforms (first row) shifts LIBERO by $+0.85$ points and LIBERO-Plus by $-3.03$ points.

\begin{table}[t]
  \centering
  \caption{Transition-state width $d_{\mathrm r}$ on LingBot-Video-1.3B (success rates, \%). All configurations use $\mathcal L_{\mathrm{act}}+\mathcal L_{\mathrm{trans}}$. Aug.: training image transforms (Table~\ref{tab:supp-transform}). Added parameters are measured relative to MoT-WAM and include $\mathbf W_\Delta$. Shaded: default RoT-WAM configuration; bold: best per column.}
  \label{tab:supp-width}
  \footnotesize
  \begin{fittable}{\columnwidth}{5}{cccrr}
    \toprule
    $d_{\mathrm r}$ & Aug. & Added params (M) & LIBERO & LIBERO-Plus \\
    \midrule
    64 & $\times$ & 8.94 & \textbf{97.90} & 72.89 \\
    \midrule
    64 & $\checkmark$ & 8.94 & 97.05 & 75.92 \\
    128 & $\checkmark$ & 19.76 & 96.55 & 78.77 \\
    \ourrow 256 & $\checkmark$ & 47.31 & 97.35 & \textbf{80.73} \\
    512 & $\checkmark$ & 126.00 & 96.10 & 76.31 \\
    1024 & $\checkmark$ & 377.75 & 97.00 & 76.18 \\
    \bottomrule
  \end{fittable}
\end{table}

\begin{figure}[t]
  \centering
  \includegraphics[width=0.88\textwidth]{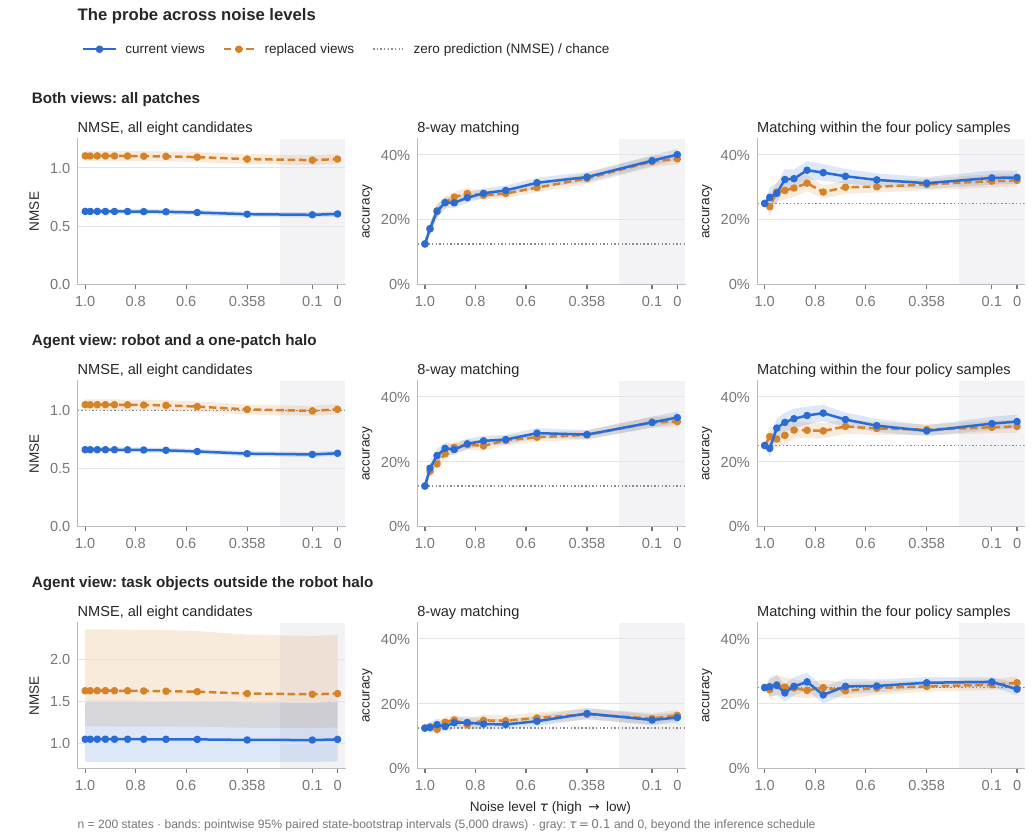}
  \caption{Counterfactual probe across flow-time noise levels (LingBot-Video-1.3B RoT-WAM, 200 LIBERO-Plus scenes): the ten inference noise levels and, on the gray background, $\tau=0.1$ and $0$. Rows correspond to all patches across both views, the robot and its one-patch halo in the agent view, and task objects outside that halo. Columns report NMSE over all eight candidates, 8-way cosine matching, and 4-way matching within the policy samples under the current (blue) and replaced (orange) views. Dotted lines indicate a zero prediction (NMSE) and random chance (matching).}
  \label{fig:supp-probe-tau}
\end{figure}

\begin{figure}[t]
  \centering
  \includegraphics[width=0.88\textwidth]{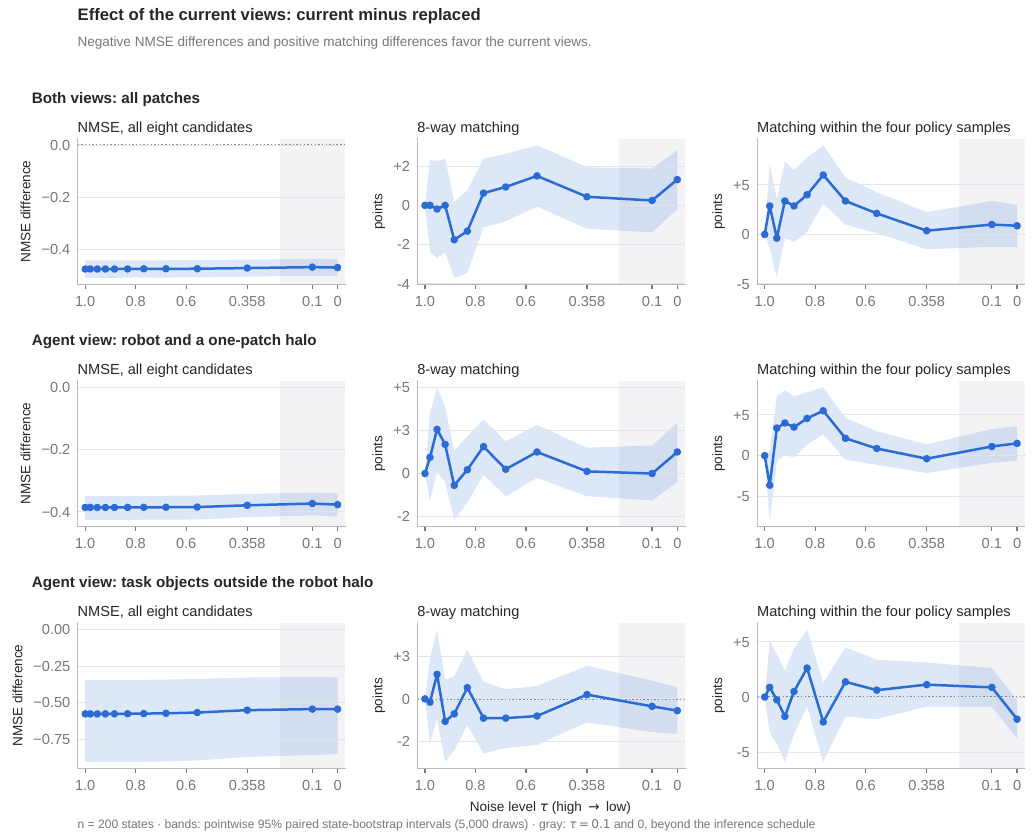}
  \caption{Paired view-grounding effect (current minus replaced views) across the metrics and spatial regions of Fig.~\ref{fig:supp-probe-tau}. Negative NMSE differences and positive matching differences indicate stronger grounding in the current views.}
  \label{fig:supp-probe-tau-paired}
\end{figure}

\subsection{Relation to the reported FastWAM}
\label{sec:supp-fastwam}

Our LingBot MoT-WAM baseline adopts the MoT architecture of FastWAM~\cite{fastwam}, which originally uses Wan2.2-TI2V-5B.
It performs within one point of the reported FastWAM on LIBERO (96.68\% vs.\ 97.60\%) and 24.03 points higher on LIBERO-Plus (75.53\% vs.\ 51.50\%~\cite{wamrobustness}). On RoboTwin~2.0, both achieve similar overall averages (40.12\% vs.\ 39.85\%) with different C2C/C2R trade-offs: our multi-task baseline is 8.08 points lower in clean scenes (C2C: 69.72\% vs.\ 77.80\%) and 8.62 points higher in randomized scenes (C2R: 10.52\% vs.\ 1.90\%), while RoT-WAM improves both metrics over our matched MoT-WAM (Table~\ref{tab:robotwin-main}).
On Wan2.2-TI2V-5B, our retrained MoT-WAM follows the reported FastWAM architecture under our unified training protocol (Sec.~\ref{sec:supp-protocol}), scoring 8.45 points higher on LIBERO-Plus and 0.80 points lower on LIBERO than the reported FastWAM numbers (Table~\ref{tab:backbone-transfer}).

\subsection{Transition-state probe}
\label{sec:supp-probe}

\paragraph{States and candidates.}
From LIBERO-Plus rollouts of RoT-WAM on LingBot-Video-1.3B, we sample 200 simulator states (50 per task suite) prior to first object contact, excluding the Noise category.
From each saved simulator snapshot, we execute eight action chunks and record the resulting ground-truth latent displacement $\boldsymbol\Delta^\star_k$: four demonstration chunks from nearby timesteps and four policy samples.
The four policy samples are selected from 16 independent policy draws via farthest-point sampling under the squared $L_2$ distance between their true latent changes within the object mask—initializing with the most distant pair and iteratively adding the candidate with the largest minimum distance to the selected set.
Because this selection depends only on ground-truth outcomes, the policy candidates span distinct object-level behaviors without biasing the evaluated predictions.
The object mask used for candidate selection is formed from the initial state and all 20 endpoints, while the evaluation mask used for matching is formed from the initial state and the eight selected endpoints.

\paragraph{Candidate input.}
Each candidate chunk is normalized with the policy normalizer and corrupted as $\mathbf A_{\tau,k}=(1-\tau)\mathbf A_k+\tau\boldsymbol\epsilon$, sharing a single Gaussian draw $\boldsymbol\epsilon$ across all eight candidates, both view conditions, and all noise levels.
The main paper reports $\tau=0.358$, the final noise level of the ten-step inference schedule (Sec.~\ref{sec:supp-objectives}).
Each candidate is evaluated in a single forward pass at fixed $\tau$ rather than along an iterative trajectory, and $\widehat{\boldsymbol\Delta}_k$ is decoded from $\mathbf D_L$ via $\mathbf W_\Delta$.

\paragraph{Replaced views.}
For each scene, the donor rollout is generated by the same checkpoint with a different policy seed on the same LIBERO-Plus task and perturbation instance, starting from the next distinct official initial state (or a different policy seed when only one initial state exists in Layout).
We select the donor frame closest in full proprioceptive state—ensuring a nearly identical robot configuration—and substitute both camera images while keeping the proprioception, language instruction, and candidate chunks fixed.

\paragraph{Metrics.}
NMSE normalizes the squared prediction error by the energy of the ground-truth change (scoring 1.0 for a zero prediction), pooled across all 200 scenes.
For cosine matching, we center both the predicted and true changes by subtracting their respective means across the eight candidates of each scene (computing the predicted mean separately for current and replaced views while sharing the true mean), flatten the residuals within the region mask, and evaluate pairwise cosine similarity.
A prediction is counted as a match if its highest cosine similarity is achieved with its own executed chunk (splitting ties equally; random chance is 12.5\%).
The three qualitative examples in Fig.~\ref{fig:probe}a are the scenes closest to the median NMSE under current views.
The robot halo is obtained by dilating the simulator's ground-truth robot segmentation mask by one patch—encompassing the manipulator and immediately adjacent regions—and covers 57\% of the agent-view patches.

\paragraph{Noise levels.}
Fig.~\ref{fig:supp-probe-tau} evaluates the probe across all ten inference noise levels as well as $\tau=0.1$ and $0$ (shaded gray), and Fig.~\ref{fig:supp-probe-tau-paired} plots the paired difference between current and replaced views; shaded bands denote pointwise 95\% paired bootstrap confidence intervals (5,000 resamples over scenes).

\paragraph{Two parts of the prediction.}
The decoded transition state combines a view-grounded component shared across candidates with a candidate-specific component.
The shared component is already established at the first denoising step: across the four policy chunks, NMSE is 0.452 at $\tau=1$ (where all candidates reduce to identical Gaussian noise) and 0.451 at both $\tau=0.358$ and $\tau=0$, whereas replacing the camera views degrades NMSE by approximately 0.53 across all noise levels (Fig.~\ref{fig:supp-probe-tau} shows the corresponding 8-candidate NMSE, which moves from 0.63 to 0.60).
This explains the effectiveness of step-1 caching (\emph{candidate, step 1} in Table~\ref{tab:ablation}b): reusing the transition state written at $\tau=1$ across the nine subsequent steps keeps every perturbation category within 0.84 points of full ten-step refinement (Table~\ref{tab:supp-categories}).
Meanwhile, the candidate-specific component strengthens as the candidate chunk becomes less noisy: 8-way matching rises monotonically from chance (12.5\%) at $\tau=1$ to 25.2\% at $\tau=0.884$, 33.1\% at $\tau=0.358$, 38.2\% at $\tau=0.1$, and 40.1\% at $\tau=0$.
This candidate-specific signal is carried by the direction of the centered prediction rather than its magnitude (centered NMSE $0.996$).
The two components arise from complementary sources: replacing the views removes the shared scene prediction but leaves candidate matching intact (32.7\% vs.\ 33.1\% at $\tau=0.358$), because the donor frame preserves the robot pose where pre-contact candidate differences reside.

\paragraph{Source and candidate.}
Centered predictions match a candidate from their own source distribution (policy vs.\ demonstration) 82\% of the time (chance 50\%) and discriminate among candidates within each source: 4-way matching reaches 53.1\% among the four demonstration chunks and 31.3\% (95\% CI: 29.5--33.1\%) among the four policy samples (chance 25.0\%).
Within the policy samples, 4-way matching peaks at 35.3\% at $\tau=0.832$ and reaches 33.0\% (31.1--35.1\%) for clean candidates; between $\tau=0.832$ and $0.556$, current views outperform replaced views by 2--6 points (95\% CIs excluding zero), while the gap narrows from the final inference step onward.

\paragraph{Where the candidate-specific part lies.}
Prior to object contact, candidate chunks differ primarily through the robot's own trajectory: pooled across scenes and candidates, the robot halo contains 98.4\% of the centered ground-truth change energy in the agent view, and 8-way matching restricted to the halo reaches 28.4\%.
On task objects outside the robot halo—which remain nearly stationary before contact—matching stays close to chance (17.0\% at $\tau=0.358$, 15.8\% at $\tau=0$) and NMSE remains near or above 1.0; evaluating contact-rich phases would test object-motion predictions directly.
Outside the robot halo, replacing the camera views raises agent-view NMSE from 0.78 to 1.33, and in the qualitative scenes of Fig.~\ref{fig:probe}a, 70--95\% of the excess error under replaced views concentrates in the wrist camera.

\subsection{Cost and latency}
\label{sec:supp-latency}

\paragraph{Training.}
On Wan2.2-TI2V-5B under identical hardware and batch configurations (8$\times$A800 GPUs, 21,700 updates), MoT-WAM requires 25.80\,h (4.28\,s/step, 40.9--43.6\,GiB peak memory per GPU) and RoT-WAM requires 26.67\,h (4.42\,s/step, 35.0--36.4\,GiB), as dropping future-video tokens reduces activation memory and largely offsets the RoT layer overhead.

\paragraph{Inference.}
Both models are profiled with static key--value caches and CUDA Graphs on a single A800 GPU in BF16 (batch size 1).
Reported latencies per 32-action chunk include VAE encoding, visual-expert prefill, and all action-expert denoising steps, excluding image preprocessing, action denormalization, and simulator stepping.
All configurations operate well within the 500\,ms control budget between planning calls (Table~\ref{tab:supp-latency}).

\begin{table}[t]
  \centering
  \caption{Success rate (\%) and end-to-end planning latency per 32-action chunk (ms) across 1, 5, and 10 denoising steps (CUDA-Graph accelerated). Bold marks the best success rate per backbone in each benchmark column.}
  \label{tab:supp-latency}
  \footnotesize
  \begin{fittable}{\columnwidth}{6}{llcrrr}
    \toprule
    Backbone & Model & Steps & ms & LIBERO & LIBERO-Plus \\
    \midrule
    Wan2.2 & MoT-WAM & 1 & 73.0 & 96.75 & 55.29 \\
     & & 5 & 110.5 & \textbf{98.20} & 58.90 \\
     & & 10 & 157.5 & 96.80 & 59.95 \\
     & RoT-WAM & 1 & 96.3 & 97.90 & 62.57 \\
     & & 5 & 173.0 & 98.15 & 65.31 \\
     & & 10 & 269.6 & 98.10 & \textbf{65.39} \\
    \midrule
    LingBot & MoT-WAM & 1 & 58.0 & 95.30 & 70.94 \\
     & & 5 & 88.7 & \textbf{97.90} & 75.73 \\
     & & 10 & 126.5 & 96.95 & 75.13 \\
     & RoT-WAM & 1 & 78.3 & 95.50 & 77.56 \\
     & & 5 & 153.7 & 97.50 & 80.66 \\
     & & 10 & 247.4 & 97.35 & \textbf{80.73} \\
    \bottomrule
  \end{fittable}
\end{table}

\begin{table}[!htb]
  \centering
  \caption{Step-1 caching (\emph{candidate, step 1}) on LingBot-Video-1.3B: ten-step success rate (\%) and latency (ms) per 32-action chunk and per denoising step.}
  \label{tab:supp-cache}
  \footnotesize
  \begin{fittable}{\columnwidth}{3}{lrr}
    \toprule
     & Full RoT & Candidate, step 1 \\
    \midrule
    LIBERO & 97.35 & 96.80 \\
    LIBERO-Plus & 80.73 & 80.54 \\
    \midrule
    Planning call, 10 steps & 246.1 & 230.1 \\
    Planning call, 5 steps & 151.3 & 144.5 \\
    Planning call, 1 step & 75.7 & 76.0 \\
    First step ($\tau=1$) & 20.27 & 20.22 \\
    Each later step & 18.92 & 17.16 \\
    \bottomrule
  \end{fittable}
\end{table}

\paragraph{Caching the transition state.}
Step-1 caching (\emph{candidate, step 1} in Table~\ref{tab:ablation}b and Sec.~\ref{sec:cost-experiments}; defined in Sec.~\ref{sec:supp-protocol}) evaluates the first matched RoT-WAM checkpoint on LingBot-Video-1.3B.
Table~\ref{tab:supp-cache} profiles step-1 caching alongside full ten-step RoT-WAM in a single benchmarking session (accounting for minor sub-millisecond variations relative to the separate timing run in Table~\ref{tab:supp-latency}).
The initial step ($\tau=1$) is identical; each subsequent step bypasses the write operation and runs 9\% faster, reducing total ten-step planning latency by 6.5\%.
Across LIBERO-Plus categories (Table~\ref{tab:supp-categories}), \emph{candidate, step 1} deviates from full ten-step refinement by at most 0.84 points (Robot) and maintains 85.18\% on Camera, compared with 77.74\% for \emph{pure-noise actions}.
Because these two variants differ both during training (supervising writes across all noise levels $\tau$ vs.\ only on independent noise at $\tau=1$) and at inference (caching the state written from the initial noise draw $\mathbf A_1$ that is subsequently denoised vs.\ resampling fresh noise), either factor may contribute to this single-run difference.

% Test-time harness (Sec. D): temporarily commented out, not deleted.
% \input{sections/s4_harness}
\FloatBarrier
\section{Extended related work}
\label{sec:supp-related}

This section complements Sec.~\ref{sec:related} with additional related work.

\paragraph{Visual foresight.}
Like diffusion~\cite{dp} and flow-matching~\cite{pi0} policies, RoT-WAM generates action chunks through iterative denoising.
Beyond the families discussed in Sec.~\ref{sec:related}, Seer couples visual foresight with an inverse dynamics model~\cite{seer}, CoT-VLA predicts an explicit subgoal image prior to outputting actions~\cite{cotvla}, and LoopVLA recurrently applies a shared Transformer block with a learned sufficiency score~\cite{loopvla}.
LingBot-VA conditions action generation on predicted video chunks alongside a key--value cache of past observations~\cite{lingbotva}.
RoT-WAM requires no test-time video rollout; instead, its prediction is a patch-aligned transition state refined layer by layer inside the action expert.

\paragraph{Auxiliary predictive targets.}
PAVE and DreamWAM discard their auxiliary prediction heads or branches at inference~\cite{pave,dreamwam}, whereas SG-WAM and Being-H0.7 retain the supervised tokens or queries~\cite{sgwam,beingh07}.
ST-WAM supervises training-only future experts with future VAE and DINOv3 representations~\cite{stwam}.
RoT-WAM supervises a transition state that remains active in the test-time policy pathway, using the per-patch displacement between independent encodings of the current and endpoint observations from the backbone's frozen VAE.
Whereas EvoScene-VLA~\cite{evoscene} jointly denoises future latent states alongside the actions, RoT-WAM writes and reads its transition state within every layer of the action expert while denoising only the action chunk.

\paragraph{Predicted motion.}
Several approaches model scene dynamics through explicit motion rather than frame reconstruction, starting from action-conditioned pixel-advection models~\cite{finn2016unsupervised}.
ATM predicts future point trajectories to condition a manipulation policy~\cite{atm}, Track2Act predicts 2D point tracks between an observation and a goal image to infer end-effector poses~\cite{track2act}, and Im2Flow2Act generates object flow to drive a flow-conditioned policy~\cite{im2flow2act}.
RoT-WAM shares this focus on spatially localized dynamics, but represents its prediction as a patch-aligned state written and read by the policy's action tokens in every layer, supervised directly by the backbone's VAE latent change rather than external point tracks or optical flow.

\paragraph{Design axes of Table~\ref{tab:design}.}
Table~\ref{tab:ablation}a--c isolates the three architectural properties in Table~\ref{tab:design} within the same 47M-parameter RoT pathway under $\boldsymbol\Delta^\star$ supervision, while Table~\ref{tab:ablation}d--f ablates the loss formulation and target with and without the transition state.
Leaving the transition state unread at inference or reading it without the attention bias (\emph{At inference}: \emph{not read}; bias: $\mathcal R=0$), replacing $\mathcal L_{\mathrm{vid}}$ with $\mathcal L_{\mathrm{trans}}$ in MoT without a state (\emph{transition} in Table~\ref{tab:ablation}f, 75.85\%, 4.88 points below RoT-WAM under the same loss), driving the write step from observation features alone via a fixed action vector (\emph{Action-written}: \emph{observation only}), removing the patch-aligned write (\emph{Patch-aligned}: \emph{uniform weights}, \emph{permuted patches}, \emph{learnable queries}), or regressing the endpoint latent $\Psi(o_e)$ instead of the displacement $\boldsymbol\Delta^\star$ each leaves LIBERO-Plus at most 2 points above MoT-WAM.
Writing the state from pure-noise actions at $\tau=1$ (\emph{pure-noise actions}) recovers most of the aggregate gain and exceeds \emph{observation only} by 4.67 points, confirming that action tokens conditioned on the task context drive the write; writing directly from the candidate $\mathbf A_\tau$ (\emph{candidate, all steps}) eliminates the parallel pass and injects the candidate's motion direction into the state (Sec.~\ref{sec:probe-experiments}).
Among published architectures (compared at the system level in Table~\ref{tab:liberoplus-main}), FLARE~\cite{flare} forms its prediction inside the policy at every step via compact unaligned queries, whereas ForeWAM~\cite{forewam} and Faster-WAM (Zhao \etal)~\cite{fasterwam} preserve the patch layout by computing future features inside the visual expert once per planning call; RoT-WAM differs from the former by maintaining the state on the patch grid and from the latter by writing and reading the state layer by layer inside the action expert. Our ablations instantiate these structural choices inside the controlled RoT pathway (\emph{learnable queries} and \emph{observation only}) rather than reimplementing the full external systems, thereby isolating the design axes directly.

\paragraph{Domain-specific evaluation and adaptation.}
LookBench benchmarks fashion image retrieval on recent product images and AI-generated fashion images~\citep{gao2026lookbench}.
ZooClaw-FashionSigLIP2 studies fashion retrieval through domain-specific fine-tuning, knowledge distillation, and weight interpolation~\citep{xue2026zooclaw}.
ZooWork-ShopRanker aligns e-commerce rerankers to shopping preferences and introduces ShopRank-Bench for preference evaluation~\citep{shoprankbench}.
FAMMA evaluates multilingual, multimodal question answering in the financial domain~\citep{famma}.

\end{document}